\documentclass[11pt,]{article}

\PassOptionsToPackage{hyphens}{url}

\usepackage[left=1in,top=1in,right=1in,bottom=1in]{geometry}
\usepackage{mathpazo}
\usepackage[T1]{fontenc}
\usepackage[utf8]{inputenc}
\usepackage{abstract}
\usepackage{amsmath}
\usepackage{longtable}
\usepackage{booktabs}
\usepackage{makecell}
\usepackage{array}
\usepackage{tabularx}
\usepackage{xcolor}
\usepackage{colortbl}
\usepackage{multirow}
\usepackage{graphicx}
\usepackage{caption}
\usepackage{rotating}
\usepackage{float}
\usepackage[section]{placeins}
\usepackage{csquotes}
\usepackage{setspace}
\usepackage{titlesec}
\usepackage[strings]{underscore}
\usepackage{natbib}
\usepackage{hyperref}
\usepackage{orcidlink}
\usepackage{listings}
\usepackage{sourcecodepro}
\usepackage{subcaption}

\newcommand*{\authorfont}{\fontfamily{ppl}\selectfont}

\newcolumntype{C}[1]{>{\centering\arraybackslash}p{#1}}

\definecolor{light-gray}{gray}{0.95}
\definecolor{steelblue}{rgb}{0.45,0.51,0.67}

\definecolor{codebg}{gray}{0.96}
\definecolor{codeframe}{gray}{0.80}
\definecolor{codecomment}{gray}{0.40}

\renewenvironment{abstract}
 {{%
    \setlength{\leftmargin}{0mm}
    \setlength{\rightmargin}{\leftmargin}%
  }%
  \relax}
 {\endlist}

\titleformat*{\section}{\normalsize\bfseries}
\titleformat*{\subsection}{\normalsize\bfseries\itshape}
\titleformat*{\subsubsection}{\normalsize\itshape}
\titleformat*{\paragraph}{\normalsize\itshape}
\titleformat*{\subparagraph}{\normalsize\itshape}

\hypersetup{
  breaklinks = true,
  bookmarks  = true,
  colorlinks = true,
  citecolor  = steelblue,
  filecolor  = steelblue,
  linkcolor  = steelblue,
  urlcolor   = steelblue,
  pdfborder  = {0 0 0},
  pdfauthor  = {Alexander Häußer},
  pdftitle   = {
    Echo State Networks for Time Series Forecasting:
    Literature Review and Bibliometric Analysis
  },
  pdfkeywords = {
    Echo State Networks,
    Reservoir Computing,
    Time Series Forecasting,
    Literature Review,
    Bibliometric Analysis,
    Forecasting Domains
  }
}

\makeatletter

\def\@maketitle{%
  \newpage
  \let\footnote\thanks
  {%
    \fontsize{24}{26}\selectfont
    \raggedright
    \setlength{\parindent}{0pt}
    \bfseries
    \@title
    \par
  }%
}

\makeatother

\newcommand\extrafootertext[1]{%
  \bgroup
  \renewcommand\thefootnote{\fnsymbol{footnote}}%
  \renewcommand\thempfootnote{\fnsymbol{mpfootnote}}%
  \footnotetext[0]{#1}%
  \egroup
}

\makeatletter
\def\fps@figure{htbp}
\makeatother

\title{Echo State Networks for Time Series Forecasting: Literature Review and Bibliometric Analysis}

\newcommand{\AuthorName}{Alexander Häußer}

\newcommand{\AuthorInstitution}{Justus-Liebig-University Giessen, Faculty
of Economics and Business Studies, Chair of Statistics and Econometrics}

\newcommand{\AuthorAddress}{Licher Strasse 64, 35394 Giessen, Germany}

\newcommand{\AuthorEmail}{alexander.haeusser@wirtschaft.uni-giessen.de}

\newcommand{\AuthorORCID}{0009-0000-5419-8479}

\newcommand{\AuthorFootnote}{%
  \AuthorInstitution, \AuthorAddress,
  \href{mailto:\AuthorEmail}{\AuthorEmail},
  {\large\orcidlink{\AuthorORCID}}\,%
  \href{https://orcid.org/\AuthorORCID}{\AuthorORCID}%
}

\newcommand{\PaperDate}{\today}

\author{}
\date{\PaperDate}

\lstdefinestyle{rcode}{
  language=R,
  basicstyle=\ttfamily\footnotesize,
  backgroundcolor=\color{codebg},
  frame=single,
  framerule=0pt,
  framesep=0.75em,
  breaklines=true,
  breakatwhitespace=true,
  columns=fullflexible,
  keepspaces=true,
  showstringspaces=false,
  keywordstyle={},
  commentstyle={},
  stringstyle={},
  numbers=none,
  captionpos=b,
  xleftmargin=0.5em,
  xrightmargin=0.5em,
  aboveskip=0.8em,
  belowskip=0.8em
}

\begin{document}
	
{% \usefont{T1}{pnc}{m}{n}
\setlength{\parindent}{0pt}
\thispagestyle{plain}
{\fontsize{18}{20}\selectfont\raggedright 
\maketitle  % title \par  

}

{
   \vskip 13.5pt\relax \normalsize\fontsize{11}{12} 
\textbf{\authorfont \AuthorName\footnote{\AuthorFootnote}} \hskip 15pt \emph{\small }   

}

}

\noindent \singlespacing 

\begin{abstract}

    \hbox{\vrule height .2pt width 39.14pc}

    \vskip 8.5pt % \small 

\noindent \textbf{Abstract:} Echo State Networks (ESNs) offer a way to
model time series data using a recurrent reservoir and a trainable
readout. This review examines how ESNs and related reservoir computing
methods are represented in time series forecasting research. It combines
a taxonomy of model design choices with a literature search on OpenAlex,
title and abstract screening, bibliometric analysis, and classification
of primary forecasting domains. The search covers publication dates
from January~2001 through September~2026. Of 7,616 English-language
records with abstracts, 726 meet the screening criteria. Publication
activity has expanded substantially: 81.1\% of the included records
were published from 2020 onward. Synthetic and benchmark data form the
largest primary domain, accounting for 35.5\% of the corpus, while
environmental applications and energy and natural resources account for
12.7\% and 9.1\%, respectively. Keyword and citation patterns likewise
show a strong connection to chaotic prediction and nonlinear dynamics.
The literature appears across physics, engineering, and neural-network
outlets, with arXiv the most frequent indexed source. Domain information
remains insufficient for 13.8\% of included records.
The review describes how the field has developed and provides a framework for
subsequent full-text analysis of reservoir design, training, and
forecast evaluation.

 \par

    \hbox{\vrule height .2pt width 39.14pc}

\end{abstract}

\vskip -8.5pt

 % removetitleabstract

\section{Introduction} \label{sec:introduction}

Time series forecasting requires models that can represent temporal
dependencies and translate them into forecasts. Recurrent neural
networks (RNNs) provide one approach to this task, but their recurrent
dynamics need not always be learned through training all network
weights. Echo State Networks (ESNs) are a form of reservoir computing (RC).
They use a fixed recurrent reservoir to transform the input history into a set of
dynamic features, while learning a readout that maps those features to
the forecasting target. This separation makes it possible to estimate
the readout using methods such as linear or ridge regression and is a
central reason for the computational appeal of ESNs
\citep{Jaeger2001, Lukosevicius2009, Lukosevicius2012}.

\extrafootertext{Preprint (\today)}
The basic principle leaves considerable room for model design. Leakage
controls the time scale of reservoir updates; deep and parallel
architectures change how reservoir representations are combined;
and connectivity, readout estimation, and hyperparameter selection
introduce further choices. Forecasts can also be generated recursively
or through direct mappings to future horizons. These choices describe
different aspects of a model and can occur together. A study described
as using a deep ESN, for example, may also use leaky-integrator units
and a ridge-regression readout.

The application setting adds another dimension. Predicting a synthetic
chaotic series and forecasting electricity demand both involve temporal
prediction, but they address different substantive questions and need
not use the same evaluation conditions. A review of ESN forecasting
therefore benefits from distinguishing work centered on benchmarks from
work centered on identifiable applications. It also needs to account
for the broader RC literature, where related
forecasting methods may be presented without the ESN label, as in
work on physical reservoirs \citep{Tanaka2019} and next generation
reservoir computing \citep{Gauthier2021}.

\citet{Cardoso2024} reviewed the use of ESNs and classical statistical
techniques for time series forecasting. The present review describes
the main choices in ESN design and examines how forecasting research
with ESNs and other RC methods is distributed across publication
outlets, application domains, and research themes. It addresses three
research questions (RQs).

\begin{enumerate}
    \item How much relevant literature is retrieved, how has publication volume changed over time, and where is this work published?
    \item Which forecasting domains are most frequently studied, and how prominent are synthetic benchmarks compared with real-world applications?
    \item What are the main research themes in the literature on forecasting with ESNs and other RC methods, and how are these themes interconnected?
\end{enumerate}

The conceptual part organizes model choices into six dimensions:
state-update formulation, reservoir architecture, internal topology,
readout training, hyperparameter optimization, and forecasting strategy.
The empirical part uses a literature search on OpenAlex covering publication dates
from January~1, 2001, through September~30, 2026. After language and
abstract-availability filters and strict title and abstract screening,
the corpus contains 726 records. Publication trends, source
rankings, citation counts, keywords, and country attributions describe
the composition of this corpus. A separate coding step assigns each
record one primary forecasting domain.

Section~\ref{sec:esn} develops the technical taxonomy.
Section~\ref{sec:methodology} describes data collection, screening, and
analysis. Section~\ref{sec:results} presents the publication,
bibliometric, and domain results, and Section~\ref{sec:summary}
discusses their implications and the priorities for further review.

\section{Echo State Networks} \label{sec:esn}

ESNs share the principle of using a recurrent reservoir to construct
temporal representations and a trainable readout to map these
representations to predictions. Within this framework, model design
involves several complementary choices: the state-update formulation,
the arrangement of reservoir modules, their internal connectivity,
readout training, hyperparameter selection, and the forecasting
strategy \citep{Jaeger2001, Lukosevicius2009, Lukosevicius2012}.

\subsection{Basic ESN}

\begin{figure}
\centering
\includegraphics[width=\linewidth]{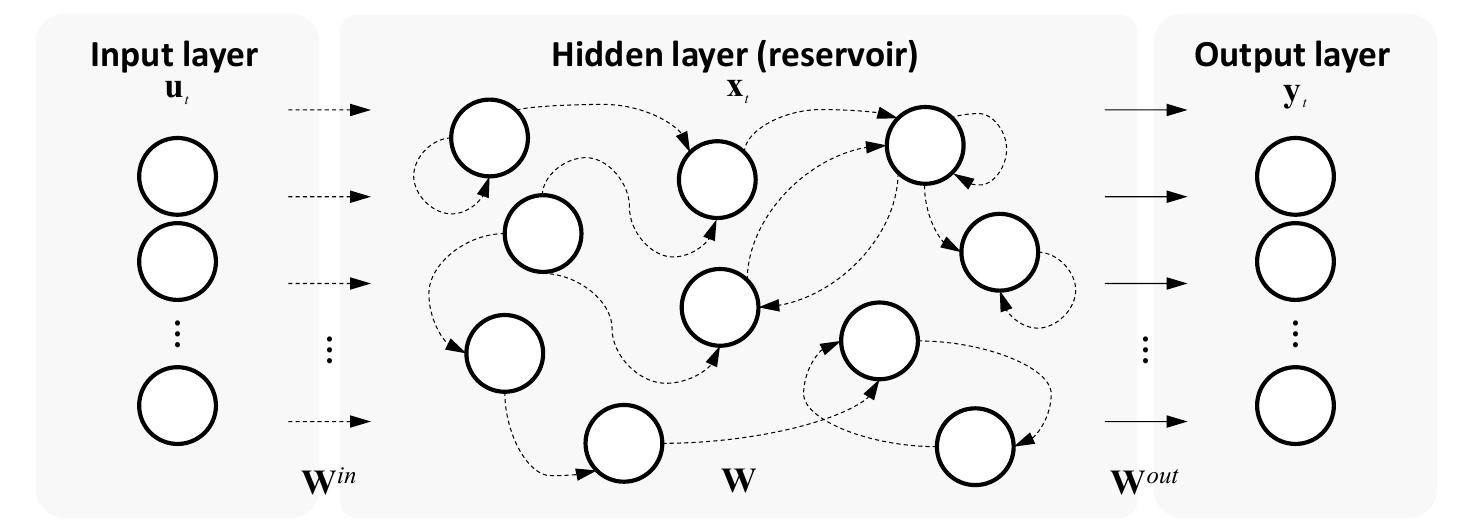}
\caption[Basic ESN architecture]{\textbf{Basic ESN architecture} with an input layer $\mathbf{u}_t$,
a hidden layer (reservoir) $\mathbf{x}_t$, and an output layer
$\mathbf{y}_t$. The example shows multiple input and output units.
Dashed arrows indicate the input weights $\mathbf{W}^{\mathrm{in}}$
and recurrent reservoir weights $\mathbf{W}$, which remain fixed after
random initialization. Solid arrows indicate the trainable readout
weights $\mathbf{W}^{\mathrm{out}}$.}
\label{fig:esn-basic}
\end{figure}

The standard ESN in Figure~\ref{fig:esn-basic} consists of three components:
an input layer, a recurrent reservoir, and an output (readout) layer. Let
\(\mathbf{u}_t \in \mathbb{R}^{N_u}\) denote the input at time \(t\),
\(\mathbf{x}_t \in \mathbb{R}^{N_x}\) the reservoir state, and
\(\mathbf{y}_t \in \mathbb{R}^{N_y}\) the output. The reservoir is a
large, sparsely connected recurrent network whose weights are randomly
initialized and then kept fixed. Only the readout layer is trained,
typically by linear regression \citep{Jaeger2001, Lukosevicius2012}.

A commonly used reservoir update equation is

\begin{equation}
\mathbf{x}_{t} = \tanh\!\left( \mathbf{W}^{\mathrm{in}} \mathbf{u}_{t} + \mathbf{W} \mathbf{x}_{t-1} \right),
\label{eq:reservoir}
\end{equation}

where \(\mathbf{W}^{\mathrm{in}} \in \mathbb{R}^{N_x \times N_u}\) is
the input-to-reservoir weight matrix and
\(\mathbf{W} \in \mathbb{R}^{N_x \times N_x}\) is the recurrent
reservoir weight matrix. The activation function is usually
\(\tanh(\cdot)\), although other bounded nonlinearities may also be
used.

The output is generated by a readout of the form

\begin{equation}
\mathbf{y}_t = \mathbf{W}^{\mathrm{out}} [1; \mathbf{x}_t; \mathbf{u}_t],
\label{eq:linear-model}
\end{equation}

where
\(\mathbf{W}^{\mathrm{out}} \in \mathbb{R}^{N_y \times (N_x + N_u + 1)}\)
contains the trainable readout weights, and
\([1; \mathbf{x}_t; \mathbf{u}_t]\) denotes concatenation of an
intercept term, the reservoir state, and optionally the current input.
In many forecasting applications, \(\mathbf{W}^{\mathrm{out}}\) is
estimated using ridge regression (\(L_2\)-regularized least squares), which
is computationally efficient even for large reservoirs. This training
scheme allows the reservoir to serve as a nonlinear feature generator
that maps the input history into a high-dimensional state space, while
the readout learns the task-specific mapping from states to forecasts.

ESNs are typically designed to satisfy the echo state property (ESP),
meaning that the reservoir state is driven primarily by the history of
the input rather than by the initial conditions. Intuitively, the
network should gradually ``forget'' its starting state, so that the
current state becomes a reproducible function of the past inputs. A
widely used practical heuristic for promoting the ESP is to control the
spectral radius \(\rho(\mathbf{W})\), that is, the largest absolute
eigenvalue of \(\mathbf{W}\). Scaling \(\mathbf{W}\) such that
\(\rho(\mathbf{W})\) is below, or close to, one often yields stable yet
expressive dynamics. This is a practical heuristic rather than a general
guarantee: the ESP also depends on the input and the reservoir dynamics,
and a spectral radius below one is neither universally sufficient nor
necessary for an input-driven nonlinear reservoir
\citep{Yildiz2012, ManjunathJaeger2013}. In time series forecasting, this balance is
important: too much contraction leads to short memory and underfitting,
whereas excessive excitation can result in unstable dynamics and poor
generalization \citep{Jaeger2001, Jaeger2002}.

\subsection{Leaky-integrator ESN}

While the basic ESN update uses the previous state only through the
recurrent term \(\mathbf{W}\mathbf{x}_{t-1}\), many time series tasks
benefit from explicit control over the reservoir's intrinsic time scale.
The leaky-integrator ESN introduces a leakage parameter
\(\alpha \in (0,1]\) that blends the previous state with a newly
computed candidate state \citep{Jaeger2007, Lukosevicius2012}:

\begin{align}
\tilde{\mathbf{x}}_{t} &= \tanh\!\left( \mathbf{W}^{\mathrm{in}} \mathbf{u}_{t} + \mathbf{W} \mathbf{x}_{t-1} \right), \\
\mathbf{x}_t &= (1-\alpha)\mathbf{x}_{t-1} + \alpha \tilde{\mathbf{x}}_t.
\label{eq:leaky-reservoir}
\end{align}

When \(\alpha = 1\), the model reduces to the standard (non-leaky) ESN.
Smaller values of \(\alpha\) slow down the state dynamics, effectively
turning each reservoir unit into a discrete-time leaky integrator. This
is often beneficial for signals with longer temporal dependencies or
smoother underlying dynamics, because a larger fraction of the previous
state is retained. Conversely, larger values of \(\alpha\) make the
reservoir more responsive to new inputs, which may be advantageous for
rapidly changing time series.

From a dynamical systems perspective, leakage provides a simple
mechanism for adjusting the reservoir's effective time constant without
changing the network topology or the underlying weight distribution. In
practice, \(\alpha\) is treated as a hyperparameter, often referred to
as the leakage rate, and selected by validation. Leakage
interacts with other ESN hyperparameters, including spectral
radius, input scaling, reservoir sparsity, and readout regularization,
so joint tuning is usually advantageous for strong predictive
performance \citep{Lukosevicius2009, Lukosevicius2012}.

\subsection{Structural variations}

\noindent\textit{Reservoir architecture}\\*[3pt]
Beyond the standard single-reservoir ESN, an important line of
development is to vary the overall reservoir architecture, that is, the
number of reservoirs and the way they are arranged. In the classical
formulation, the model contains one recurrent reservoir whose states are
mapped to the readout. This single-reservoir design remains attractive
because it is simple, computationally efficient, and often sufficient
for many forecasting tasks \citep{Jaeger2001, Lukosevicius2012}.

\begin{figure}
\centering
\includegraphics[width=\linewidth]{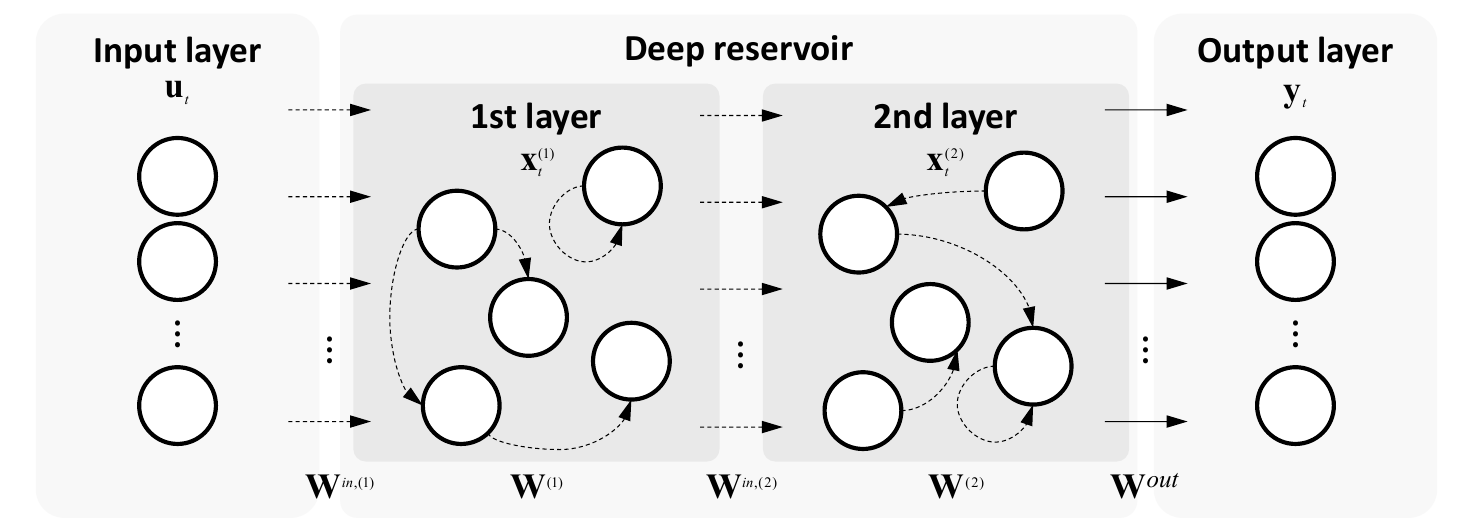}
\caption[Deep ESN architecture]{\textbf{Deep ESN architecture} with an input layer $\mathbf{u}_t$,
two stacked reservoir layers $\mathbf{x}^{(1)}_t$ and
$\mathbf{x}^{(2)}_t$, and an output layer $\mathbf{y}_t$. Dashed
arrows indicate the fixed weights from the input to the first reservoir
($\mathbf{W}^{\mathrm{in},(1)}$), between the two reservoirs
($\mathbf{W}^{\mathrm{in},(2)}$), and within each reservoir
($\mathbf{W}^{(1)}$ and $\mathbf{W}^{(2)}$). Solid arrows indicate the
trainable readout weights $\mathbf{W}^{\mathrm{out}}$ connecting the
second reservoir to the output layer.}
\label{fig:esn-deep}
\end{figure}

One major architectural extension is the deep ESN, in which several
reservoirs are stacked hierarchically so that the state of each
reservoir layer is driven by the state of the previous layer. In this
way, the network forms a composition of recurrent dynamical systems, as
illustrated in Figure \ref{fig:esn-deep}, which shows a deep ESN with an
input layer, two reservoir layers, and an output layer. The motivation
for this architecture is that different reservoir layers may capture
temporal dependencies at different time scales or levels of abstraction.
\citet{GallicchioMicheli2017ESP} examine the conditions under which
the echo state property holds across layers.
\citet{GallicchioMicheliPedrelli2017} investigate how stacking
reservoirs affects the temporal representations that emerge in
successive layers.

A related architectural direction is given by parallel ESNs, where
several reservoirs operate side by side rather than in a strict stack.
Their states are then concatenated or otherwise combined before the
readout. Such designs aim to enrich the representation capacity of the
model by allowing different reservoirs to process different views,
scales, or resamplings of the input sequence. In contrast to a deep
architecture, where information flows sequentially through layers,
parallel or grouped architectures extract multiple dynamical feature
sets simultaneously. Recent work on multi-reservoir ESNs has shown that
this modular design can improve predictive performance and memory
capacity, especially when the sub-reservoirs are constructed to capture
complementary temporal characteristics \citep{LiTanaka2022}. A related
broadening strategy is the so-called broad ESN, which expands the
reservoir representation through multiple parallel enhancement
components rather than through depth \citep{YaoWang2019}.

Overall, reservoir architecture determines how recurrent computation is
organized at the system level. Single-reservoir ESNs provide the
simplest baseline, deep ESNs introduce hierarchical temporal processing
through stacked reservoirs, and parallel or grouped multi-reservoir ESNs
broaden the representation space by combining several recurrent modules.
These variants preserve the core reservoir computing principle of fixed
recurrent dynamics with a trained readout, while expanding the range of
temporal representations that can be obtained from the reservoir states
\citep{Gallicchio2018, YaoWang2019, LiTanaka2022}.

\begin{figure}
\centering
\includegraphics[width=\linewidth]{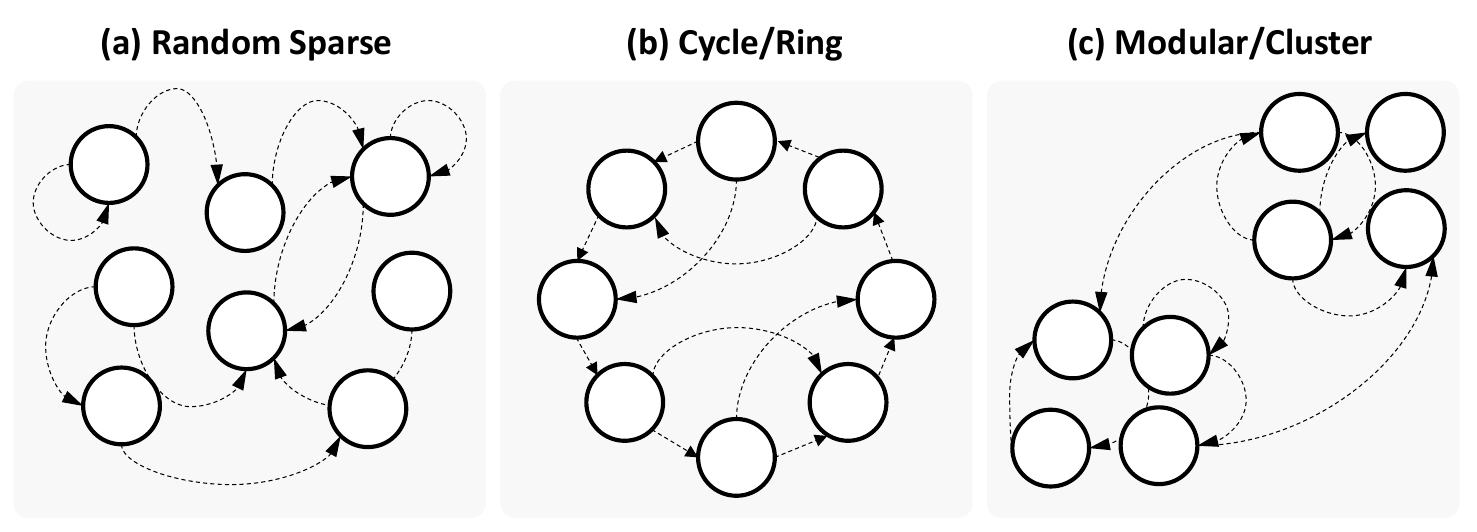}
\caption[Reservoir topologies]{\textbf{Reservoir topologies.} Each circle represents a
reservoir unit and each arrow a directed connection. Panel~(a) shows
a sparse random reservoir. In panel~(b), the units form a directed
ring with additional connections that skip intermediate units.
Panel~(c) shows a modular reservoir with dense connections within
each of the two groups and fewer connections between them.}
\label{fig:esn-topology}
\end{figure}

\medskip\noindent\textit{Reservoir topology}\\*[3pt]
Whereas architecture describes the arrangement of reservoir modules,
topology describes the internal connectivity pattern within a reservoir.
Figure~\ref{fig:esn-topology} illustrates three such patterns.
In the basic ESN, the recurrent weight matrix is typically initialized as a
sparse random graph. This random sparse topology is popular because it
is easy to generate, computationally efficient, and often sufficient to
produce rich nonlinear dynamics when combined with appropriate scaling
of the spectral radius and input weights. For this reason, random sparse
reservoirs are commonly used as the default baseline in the ESN
literature \citep{Jaeger2001, Jaeger2002, Lukosevicius2012}.

However, random sparsity is not the only possible choice. An influential
alternative is the cycle or ring reservoir, where the reservoir units
are connected in a simple directed cycle \citep{RodanTino2011},
optionally with a small number of regular jump connections. \citet{RodanTino2012} showed that such
deterministically constructed reservoirs can achieve competitive
performance despite their very simple structure, challenging the view
that high-quality ESN reservoirs must be random.

More structured topologies have also been proposed to induce local
specialization or more organized information flow within the reservoir.
In modular or clustered reservoirs, units are partitioned into groups
with denser intra-group connections and sparser inter-group connections.
The intuition is that modular organization may support a balance between
local processing and global integration, thereby improving the diversity
of reservoir dynamics. Early work on highly clustered, scale-free
reservoirs explored this idea by constructing ESNs with non-random graph
structure inspired by complex networks \citep{DengZhang2006}, while
later studies investigated modular reservoir computing more explicitly
for task decomposition and specialized processing
\citep{WaegemanAntoneloWyffelsSchrauwen2009}.

Reservoir topology therefore provides a further design choice within a
given architecture. Random sparse, cyclic, and modular connectivity can
be considered alongside the state-update formulation and the arrangement
of reservoir modules. Their suitability depends on the temporal
structure of the task and the resulting reservoir dynamics
\citep{Lukosevicius2012, RodanTino2012}.

\subsection{Training and model selection}

In addition to differences in formulation, architecture, and topology,
ESN studies also vary in how the model is trained and how its
hyperparameters are selected. While the defining feature of the
classical ESN framework is that only the readout is trained and the
reservoir remains fixed, the literature differs substantially in the
choice of readout estimator, the use of regularization, and the
procedure used to determine hyperparameters such as reservoir size,
spectral radius, input scaling, leakage rate, and sparsity
\citep{Jaeger2001, Lukosevicius2012}.

Two related but distinct issues arise. The first is readout training, that
is, the algorithm used to estimate the output weights given the
reservoir states. The second is hyperparameter optimization, that is,
the procedure used to select the ESN design parameters prior to or
alongside training. These are separate dimensions of the taxonomy: a
readout estimator such as ridge regression can be combined with different
search procedures, including grid search, random search, or Bayesian
optimization. Likewise, an online readout update does not by itself
specify how the reservoir hyperparameters are selected.

\medskip\noindent\textit{Readout training}\\*[3pt]
A central advantage of ESNs is that training is usually restricted to
the readout layer, while the input and recurrent reservoir weights
remain fixed after initialization. In the classical ESN formulation, the
readout is most commonly estimated by linear regression, often in the
form of ridge regression. This choice is attractive because it is
computationally efficient, numerically stable, and well suited to the
high-dimensional and often collinear state vectors generated by the
reservoir \citep{Jaeger2001, Lukosevicius2012}. Ridge regression therefore provides a useful baseline for comparing
readout estimators.

Beyond standard ridge regression, several studies have considered
alternative estimators for the readout weights in order to improve
sparsity, interpretability, robustness, or online adaptability. One approach
is to select which reservoir units contribute to the readout.
\citet{KobialkaKayani2010} compared two feature selection algorithms
and reported lower generalization errors after excluding irrelevant
units. A second approach uses a penalty on the readout weights.
\citet{QiaoWangYang2019} developed an adaptive LASSO
(least absolute shrinkage and selection operator) ESN, in which the
output weights are estimated using adaptive \(L_1\)-regularization to
handle collinearity and obtain sparse readout solutions.

A further extension combines \(L_1\) and \(L_2\) penalties in an
elastic net formulation. This is particularly useful when the
reservoir states are strongly correlated, since the elastic net can
simultaneously promote shrinkage and sparse selection. \citet{XuHan2016}
proposed an adaptive elastic ESN for multivariate time series
prediction, using an adaptive elastic net to select reservoir
features and estimate their readout weights. In
a related spirit, \citet{DolinskyHiroseKonishi2018} studied locally
regularized orthogonal forward regression readouts, which aim to
identify the most relevant echo-regressors and build more parsimonious
and interpretable readout models.

Another important distinction concerns batch versus online training. In
many forecasting applications, the readout is estimated once on a fixed
training sample using ordinary least squares (OLS) or ridge regression.
However, for streaming data or adaptive forecasting tasks, online
sequential learning is often preferable. Two standard
methods for updating weights online are least mean squares (LMS)
and recursive least squares (RLS) \citep{Haykin2002}.
\citet{Jaeger2003} applied RLS to the ESN readout.
Subsequently,
\citet{YangQiaoAhmadNieWang2019} proposed an online sequential ESN with
sparse RLS, combining recursive least squares with sparsity-inducing
penalties in order to improve estimation accuracy while simultaneously
controlling network size.

Readout training includes unregularized least squares, ridge
regression, LASSO, elastic net regularization, and online updates such
as LMS or RLS. These options describe both estimation criteria and
update procedures, so they are not mutually exclusive. For example,
online estimation can be combined with regularization, as illustrated
by sparse RLS \citep{YangQiaoAhmadNieWang2019}.

\medskip\noindent\textit{Hyperparameter optimization}\\*[3pt]
Although ESNs are easier to train than fully trainable RNNs, their
predictive performance depends strongly on the choice of
hyperparameters. Important examples include reservoir size, spectral
radius, input scaling, sparsity, leakage rate, washout length, and
regularization strength of the readout \citep{Lukosevicius2012}. In
practice, the quality of an ESN can deteriorate substantially when these
parameters are poorly tuned, particularly when the reservoir operates
close to the edge of stability or chaos \citep{Matzner2022}.

Manual tuning and grid search are common approaches to ESN
hyperparameter selection \citep{Matzner2022}. \citet{Lukosevicius2012}
suggests starting with a coarse grid to identify promising regions
of the search space before refining the grid.

Random search instead samples configurations from specified parameter
ranges or distributions, allowing a fixed evaluation budget to cover
different combinations without enumerating a full grid
\citep{BergstraBengio2012}. Both procedures select configurations
according to validation performance.

At the same time, the ESN literature increasingly emphasizes automated
hyperparameter optimization. One influential direction is Bayesian
optimization, which treats the validation error as an expensive
black-box objective and iteratively explores promising regions of the
parameter space \citep{SnoekLarochelleAdams2012}.
\citet{YpermanBecker2016} applied Bayesian optimization to ESNs and
nonlinear delay reservoirs, tuning up to six hyperparameters jointly.
\citet{CerinaSantambrogioFrancoGallicchioMicheli2020} developed
EchoBay, which uses Bayesian optimization to select ESN configurations
under memory and time constraints. In their experiments, EchoBay
reduced training time relative to grid and random search while
maintaining comparable predictive performance.

Another line of work uses evolutionary and population-based methods.
Genetic algorithms have been employed to search over ESN hyperparameters
such as spectral radius, reservoir size, sparsity, and even topology,
especially when the search space is large or contains discrete design
choices. For example, \citet{ValenciaVellascoFigueiredo2023} proposed a
genetic-algorithm-based ESN optimization framework that jointly tunes
network hyperparameters and selects suitable reservoir configurations.
A sparse grid can miss
strong but unexpected parameter configurations, especially in nonlinear
ESN settings with highly sensitive performance landscapes
\citep{Matzner2022}.

\subsection{Forecasting strategies}

In addition to differences in formulation, structure, and training, ESN
forecasting approaches also differ in how multi-step predictions
are generated. This distinction is important because the same ESN can be
used in different forecasting modes depending on the prediction
objective and the forecast horizon. In the broader time series
forecasting literature, two of the most common strategies are recursive
forecasting and direct forecasting. In the recursive strategy, a model
is trained for one-step-ahead prediction and then iterated forward by
feeding its own forecasts back into subsequent prediction steps. In the
direct strategy, the forecast for each horizon is learned directly,
without generating intermediate forecasts recursively
\citep{Chevillon2007, BenTaiebBontempiAtiyaSorjamaa2012, BenTaiebHyndman2012}.

For ESNs, this distinction is especially relevant because the reservoir
provides a dynamic state representation that can support both
strategies. Multi-step forecasting can be implemented either by running
the trained ESN autonomously in closed loop \citep{Lukosevicius2012}
or by estimating horizon-specific readouts from the reservoir states
\citep{Ballarin2025}.

\medskip\noindent\textit{Recursive forecasting (closed-loop)}\\*[3pt]
Recursive forecasting, also called iterated or closed-loop forecasting,
is based on training the ESN for one-step-ahead prediction and then
generating longer-horizon forecasts by repeatedly applying the model to
its own previous predictions. During training, observed values drive
the reservoir. During forecasting, however, future
observations are no longer available, so predicted values must be reused
in subsequent prediction steps, depending on the specific ESN
formulation \citep{Lukosevicius2012, Viehweg2023}.

In an autoregressive ESN, this may take the form of feeding
\(\hat{y}_{T+1 \mid T}\) back as the next input. More generally,
recursive forecasting means that once the observed history ends at time
\(T\), subsequent forecasts depend partly on previous forecasts rather
than exclusively on observed values
\citep{Chevillon2007, BenTaiebBontempiAtiyaSorjamaa2012}.

The main advantage of recursive forecasting is that it requires training
only a single one-step-ahead readout, making it computationally
efficient and easy to implement. It also aligns naturally with the
generative or autonomous operation mode of ESNs discussed in the RC
literature \citep{Lukosevicius2012}. Its main drawback is that forecast
errors can accumulate over the forecast horizon: a small error at an
early step may affect the future reservoir trajectory and thereby
distort later forecasts. This issue is well known both in the general
multi-step forecasting literature and in ESN work involving feedback or
autonomous generation
\citep{Chevillon2007, BenTaiebBontempiAtiyaSorjamaa2012, Lukosevicius2012}.

\medskip\noindent\textit{Direct and multiple-output forecasting}\\*[3pt]
In direct forecasting, a separate prediction function is estimated for
each horizon \(h\) using information available at the forecast origin.
For an ESN, horizon-specific readouts can map the reservoir states
obtained from the observed history to the corresponding future targets.
Intermediate forecasts are not fed back into the model
\citep{Chevillon2007, BenTaiebBontempiAtiyaSorjamaa2012}.

A related alternative is multiple-output forecasting, in which one
vector-valued readout predicts several future horizons simultaneously.
The distinction is between horizon-specific estimation and a
multiple-output mapping. For linear readouts with separable losses and
penalties, jointly representing the outputs does not necessarily couple
their estimation; any sharing across horizons depends on the readout
specification. Direct and multiple-output forecasting both avoid
recursive feedback
\citep{BenTaiebBontempiAtiyaSorjamaa2012}.

Avoiding feedback prevents intermediate prediction errors from being
propagated through subsequent forecast inputs, although forecast error
can still increase with the horizon. Horizon-specific readouts provide
flexibility but require additional estimation, whereas multiple-output
models use a common model structure across horizons. Neither strategy
is uniformly preferable; the choice depends on the data, forecast
horizon, and model specification
\citep{Chevillon2007, BenTaiebHyndman2012,
BenTaiebBontempiAtiyaSorjamaa2012}.

\subsection{Taxonomy of ESN design choices}

Table \ref{tab:esn-variation} brings together the six dimensions discussed
above. The first three describe reservoir construction and dynamics.
The remaining dimensions describe estimation, model selection, and the
generation of forecasts. The \textit{Other} categories accommodate
additional variants or methods within the respective dimensions.

The dimensions describe different aspects of a model and can be
combined. For example, a deep ESN may use leaky-integrator units,
sparse random connections, and a ridge-regression readout.

\begin{table}[htbp]
\centering
\begin{tabularx}{\linewidth}{@{}p{2.45cm} l X@{}}
\toprule
\textbf{Dimension} & \textbf{Design choice} & \textbf{Description} \\
\midrule
\multirow{2}{=}{Formulation} 
& \textbf{Basic ESN}
& Standard ESN without leakage \\
\cmidrule(l){2-3}
& \textbf{Leaky ESN}
& ESN with leakage rate/leaky-integrator update \\
\midrule
\multirow{4}{=}{Architecture} 
& \textbf{Single reservoir} 
& One reservoir module connected to the readout \\
\cmidrule(l){2-3}
& \textbf{Deep ESN}
& Multiple reservoirs stacked in depth (sequentially) \\
\cmidrule(l){2-3}
& \textbf{Parallel ESN} 
& Multiple reservoirs arranged side by side (parallel) \\
\cmidrule(l){2-3}
& \textbf{Other} 
& Other reservoir arrangements \\
\midrule
\multirow{4}{=}{Topology} 
& \textbf{Random sparse} 
& Standard sparse random recurrent connections \\
\cmidrule(l){2-3}
& \textbf{Cycle/Ring}
& Deterministic cyclic or ring-like reservoir \\
\cmidrule(l){2-3}
& \textbf{Modular/Cluster} 
& Grouped reservoir with non-uniform connectivity \\
\cmidrule(l){2-3}
& \textbf{Other} 
& Other internal connectivity patterns \\
\midrule
\multirow{5}{=}{Training}
& \textbf{Ridge regression}
& Readout trained by $L_2$-type shrinkage penalty \\
\cmidrule(l){2-3}
& \textbf{LASSO}
& Readout trained with $L_1$-type sparsity penalty \\
\cmidrule(l){2-3}
& \textbf{Elastic net}
& Readout trained with combined $L_1$ and $L_2$ regularization \\
\cmidrule(l){2-3}
& \textbf{LMS/RLS}
& Sequential updates using LMS, RLS, or related methods \\
\cmidrule(l){2-3}
& \textbf{Other}
& Other readout-training methods \\
\midrule
\multirow{6}{=}{Optimization}
& \textbf{Manual search}
& Manual, trial-and-error, or heuristic selection \\
\cmidrule(l){2-3}
& \textbf{Grid search}
& Validation over a predefined hyperparameter grid \\
\cmidrule(l){2-3}
& \textbf{Random search}
& Hyperparameter search over random configurations \\
\cmidrule(l){2-3}
& \textbf{Bayesian}
& Bayesian or surrogate-based optimization \\
\cmidrule(l){2-3}
& \textbf{Evolutionary}
& Genetic or other evolutionary optimization \\
\cmidrule(l){2-3}
& \textbf{Other}
& Other hyperparameter search strategies \\
\midrule
\multirow{3}{=}{Forecasting}
& \textbf{Recursive}
& Iterated one-step-ahead forecasts \\
\cmidrule(l){2-3}
& \textbf{Direct}
& Horizon-specific readouts to predict future steps directly \\
\cmidrule(l){2-3}
& \textbf{Other}
& Other forecasting strategies \\
\bottomrule
\end{tabularx}
\caption[Taxonomy of ESN design choices]{\textbf{Taxonomy of ESN design choices.} The six
dimensions cover reservoir formulation, architecture, topology,
readout training, hyperparameter optimization, and forecasting
strategy. Choices across dimensions can be combined. For example,
a deep ESN can use ring reservoirs and a separate readout for each
forecast horizon. The taxonomy is not exhaustive.}
\label{tab:esn-variation}
\end{table}

\section{Methodology} \label{sec:methodology}

The literature search on OpenAlex \citep{Priem2022} covered publications from
January~1, 2001, through September~30, 2026. The search included the broader term
\enquote{reservoir computing} to capture studies that describe their
approach without explicitly referring to ESNs.
Listing~\ref{lst:search-string} gives the full query.

\begin{lstlisting}[
  caption={[OpenAlex search string]\textbf{OpenAlex search string.} The three groups of search terms
    refer to the method, the type of data, and the forecasting task. A record
    must match at least one term in each group.},
  label={lst:search-string}]
("echo state network" OR "ESN" OR "reservoir computing") AND
("time series" OR "time-series") AND
(forecast OR predict)
\end{lstlisting}

Only English-language records with an abstract were eligible for
screening. Each OpenAlex record formed a separate unit of analysis.
A preprint and a subsequent journal article therefore counted as two
publications if OpenAlex assigned them separate identifiers.

A structured prompt guided the assessment of each title and abstract
against the four criteria in Table~\ref{tab:screening-criteria}.
The bibliographic record helped establish the publication type.
Inclusion required clear evidence that the paper met all four
criteria. A study that used an ESN to classify time series, for
example, satisfied the topic criterion. It qualified for inclusion
only if forecasting future values was also a central task.

\begin{table}[htbp]
\centering
\small
\begin{tabularx}{\linewidth}{@{}l l >{\raggedright\arraybackslash}X@{}}
\toprule
\textbf{Code} & \textbf{Criterion} & \textbf{Requirement for inclusion} \\
\midrule
SC.1 & \textbf{Topic} & The publication develops, applies, evaluates, reviews, or discusses an ESN or another RC method in detail. \\
\midrule
SC.2 & \textbf{Task} & Forecasting future values from past observations is a central task. \\
\midrule
SC.3 & \textbf{Publication type} & The record is a scholarly work, such as a journal article, conference paper, review, or preprint. \\
\midrule
SC.4 & \textbf{Information} & The title and abstract give enough detail to assess the method and the task. \\
\bottomrule
\end{tabularx}
\caption[Screening criteria]{\textbf{Screening criteria for inclusion in the review.} The
four criteria concern the method, the forecasting task, the publication
type, and the information available in the title and abstract. A record
must meet all four criteria. For example, a forecasting study that
mentions RC only in passing may meet the task criterion (SC.2) but
fail the topic criterion (SC.1).}
\label{tab:screening-criteria}
\end{table}

The records retained after screening formed the basis for all three
research questions. For the first question, we counted publications
by year and by outlet. To put changes in annual output in context,
we also calculated the proportion of screened records that qualified
for inclusion each year. The figures for 2026 cover January through
September.

The authors' affiliations provided additional information on the
geographical distribution of this research. Each paper was assigned
to the country of the first listed corresponding author or, if none
was listed, the first author. Affiliations in more than one country
indicate international collaboration.

The second research question concerns what the studies forecast.
A paper may list both a benchmark and an application among its
keywords without indicating which is its main focus. We therefore
classified each paper by the primary forecasting target described in
its title and abstract. A separate prompt defined nine categories
(Appendix Table~\ref{tab:forecasting_domains}). For example, forecasts
of wind speed fall under environmental applications, whereas forecasts
of wind power generation belong to energy and natural resources.

When a paper covered both an application and a benchmark, the
application took precedence. For papers covering several applications,
the dominant application determined the domain. The category
\textit{Other Applications} includes studies with no dominant
application and those with targets outside the six named domains.
For the comparison with benchmarks, we combined these six domains
with \textit{Other Applications}. All shares refer to the full set of
included records, including those whose target could not be determined
(\textit{Not Identifiable}).

Each paper contributes to a single domain in this comparison, but it
may address several research themes. For the third research
question, we first examined the topics of the most cited papers.
The ranking draws on all citations recorded by OpenAlex at the time
of data collection, including those from papers outside the review.
The counts are unadjusted for field or year of publication.

To identify recurring topics across the full set of papers, we
ranked keywords and broader subject terms (OpenAlex concepts)
separately by frequency. The thematic map groups keywords that tend
to appear together in the same papers. It shows how closely terms
within each group are connected and how strongly they relate to terms
in other groups \citep{Cobo2011}.

Data collection and analysis were conducted in R \citep{RCoreTeam2026}.
Bibliographic records were retrieved using the package \lstinline|openalexR|
\citep{Aria2023}, and the bibliometric analysis was performed
using \lstinline|bibliometrix| \citep{AriaCuccurullo2017}.
Data and scripts are available upon request.

\begin{figure}[H]
\centering
\includegraphics[width=0.82\linewidth]{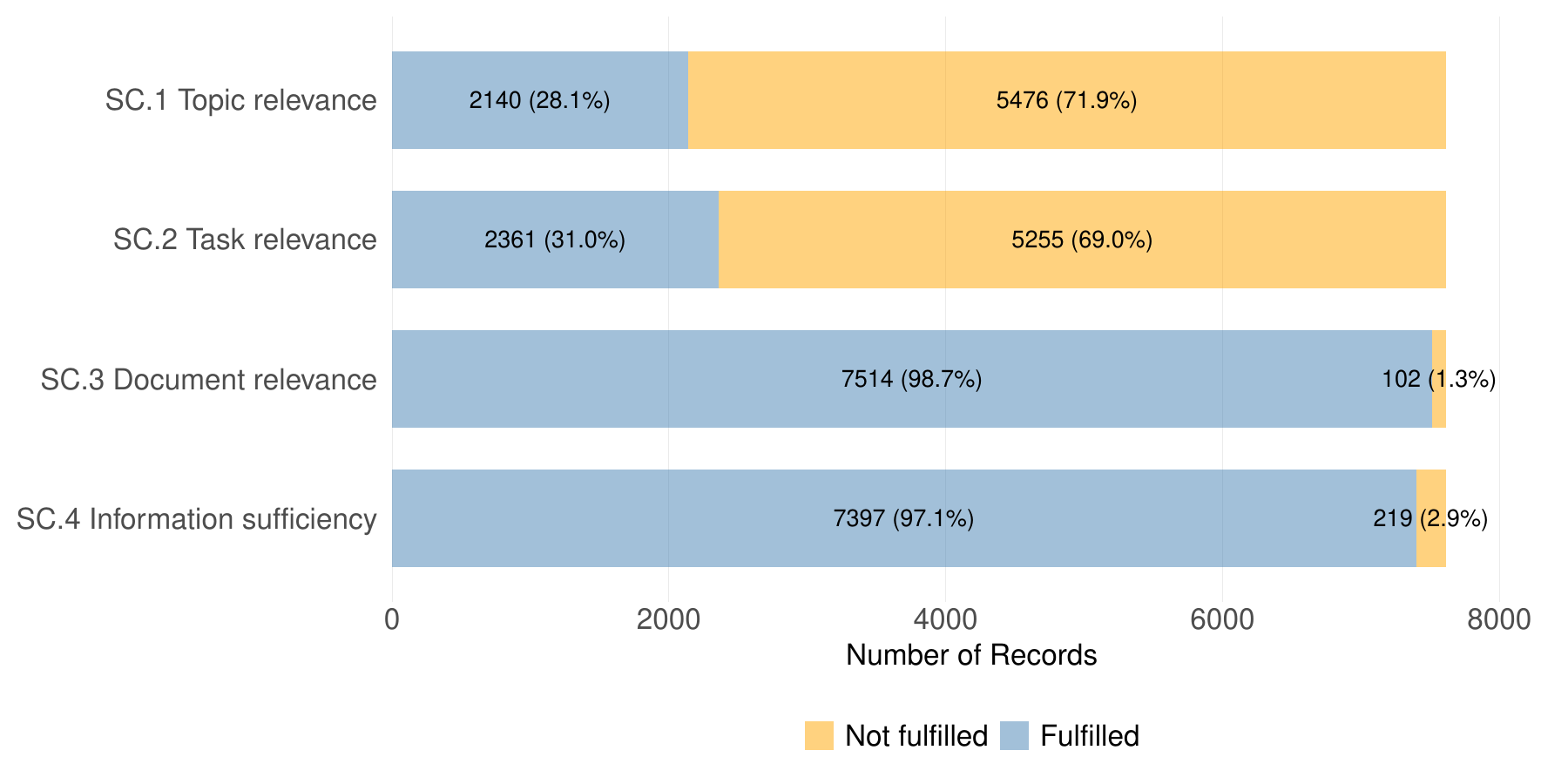}
\caption[Screening outcomes by criterion]{\textbf{Screening outcomes by criterion.} Each bar
represents all 7,616 screened records. Blue segments show how many
records met each criterion in Table~\ref{tab:screening-criteria}
and yellow segments show how many failed it. Percentages refer to
all screened records. A record could fail several criteria. Only
records that met all four qualified for inclusion.}
\label{fig:screening-criteria}
\end{figure}

\section{Results} \label{sec:results}
\begin{figure}[H]
\centering
\includegraphics[width=0.90\linewidth]{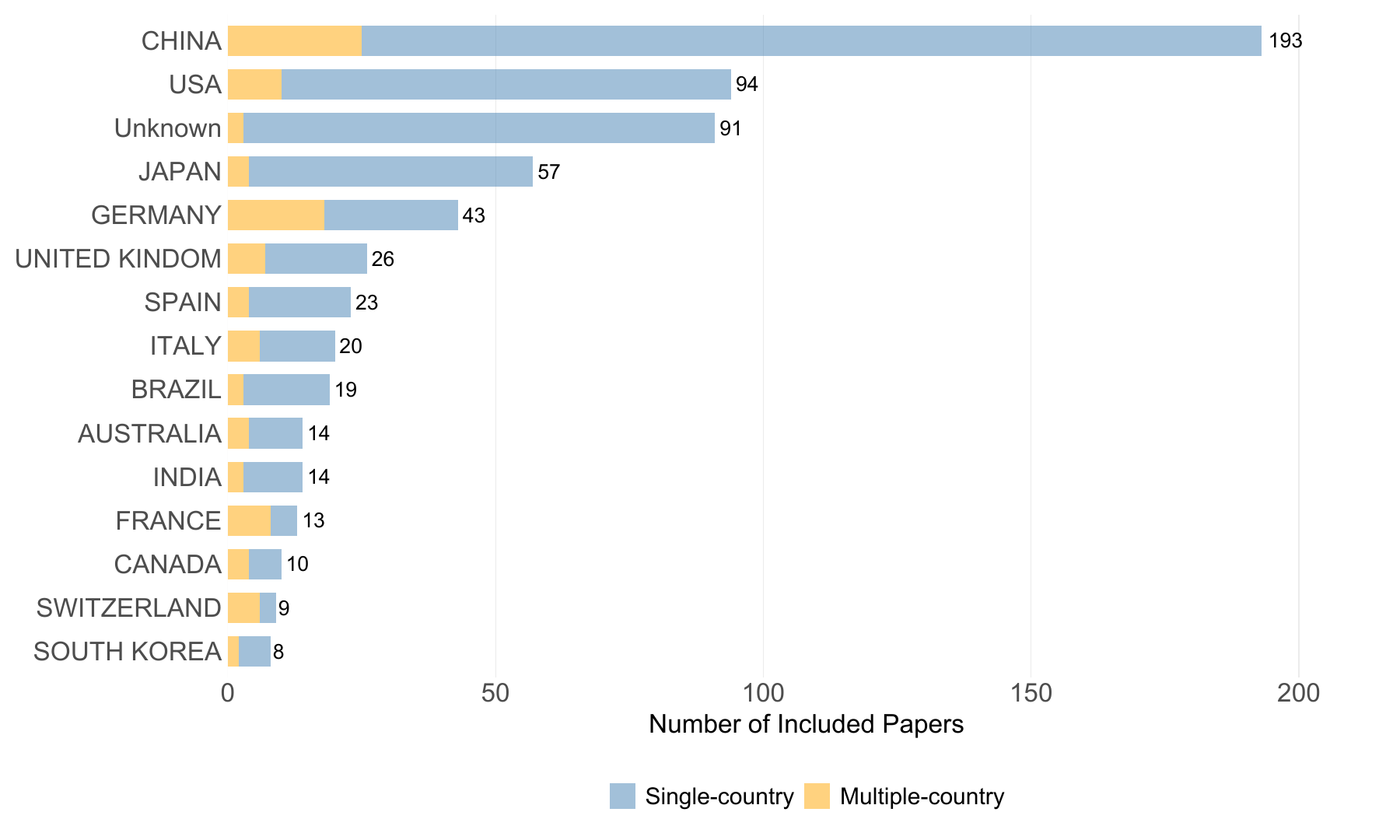}
\caption[Publications and international collaboration by country]{\textbf{Publications and international collaboration by country.}
Each paper counts once, under the country of the first listed
corresponding author or, if none is listed, the first author. Blue
segments represent papers with affiliations in one country and yellow
segments those with affiliations in several countries. The number
beside each bar gives the total. \textit{Unknown} denotes papers
that could not be assigned to a country.}
\label{fig:countries}
\end{figure}

\begingroup
\setlength{\intextsep}{9pt plus 2pt minus 2pt}

\subsection{Publication trends and outlets}

\noindent \emph{RQ1: How much relevant literature is retrieved, how has publication volume changed over time, and where is this work published?}\par\smallskip

The search returned 9,185 records, of which 8,242 were in English.
After excluding 626 records without abstracts, 7,616 remained for
screening. Of these, 726 (9.5\%) met all four criteria. The included
publications cover forecasting with ESNs and other RC methods from
2004 through September~2026.

The low inclusion rate largely reflects the limited overlap between
two groups of papers. As Figure~\ref{fig:screening-criteria} shows,
about three in ten records discussed RC methods in detail and a
similar proportion focused on forecasting. Far fewer met both
criteria, although almost all records satisfied the requirements
for publication type and sufficient information.

Of the 726 publications that met all four criteria, more than four
in five appeared from 2020 onward.
Annual output rose from 27 papers in 2019 to 124 in 2024 and remained
close to that level in 2025. The last two complete years alone
contributed about as many papers as the entire period through 2021.

\begin{figure}[H]
\centering
\includegraphics[width=0.86\linewidth]{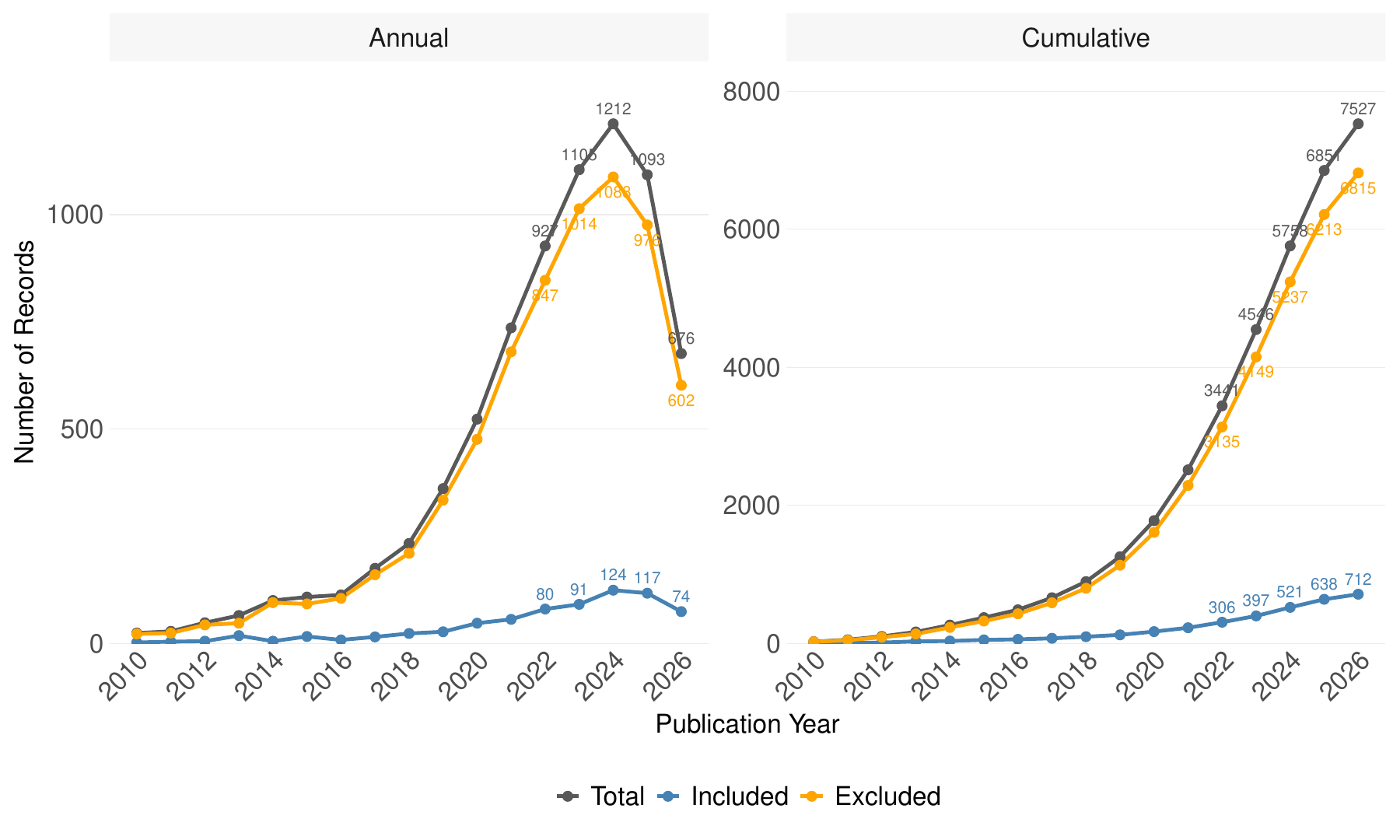}
\caption[Annual and cumulative screening outcomes]{\textbf{Annual and cumulative screening outcomes}
by publication year. The left panel shows the number of records screened
(gray), included (blue), and excluded (orange) each year. The right
panel shows cumulative counts since 2010 on a different vertical scale.
Both panels omit 89 earlier records, including 14 that met all four
criteria. The 2026 counts cover January through September.}
\label{fig:screening-trend}
\end{figure}

The annual counts in Figure~\ref{fig:screening-trend} show that the
broader literature retrieved by the search grew rapidly as well.
Between 2019 and 2025, the number of included papers more than
quadrupled, while their share of all screened records rose from
7.5\% to 10.7\%. Even in recent years, roughly nine out of ten
records still fell outside the scope of the review. The final
observation covers only the first nine months of 2026, leaving open
whether the slight decline in 2025 continued
(Appendix Table~\ref{tab:screening-trend}).

Figure~\ref{fig:publication-outlet} shows where this work appeared
over the full review period. The most frequent source is the preprint
repository arXiv, with 93 records. Among journals,
\textit{Chaos} leads with 31 publications, followed by \textit{IEEE
Access} and \textit{Scientific Reports}. The remaining outlets include
journals in physics, neural networks, and energy as well as conference
proceedings in control engineering (Appendix
Table~\ref{tab:publication-outlets}).

None of the 15 leading outlets specializes in forecasting. Studies
of electricity demand, for example, appear in \textit{Energies}
\citep{Ribeiro2020}, \textit{IEEE Access} \citep{Bianchi2015}, and
conference proceedings \citep{SinhaLucheroni2024}. A review limited
to specialist forecasting journals would miss these contributions.

A single study can also appear in more than one outlet.
\citet{Guerra2023} published their study of probabilistic load
forecasting in \textit{IEEE Access}. OpenAlex also indexes the
earlier arXiv preprint \citep{Guerra2023Preprint}. Each outlet
receives one count for the same forecasting exercise.

\begin{figure}[H]
\centering
\includegraphics[width=0.86\linewidth]{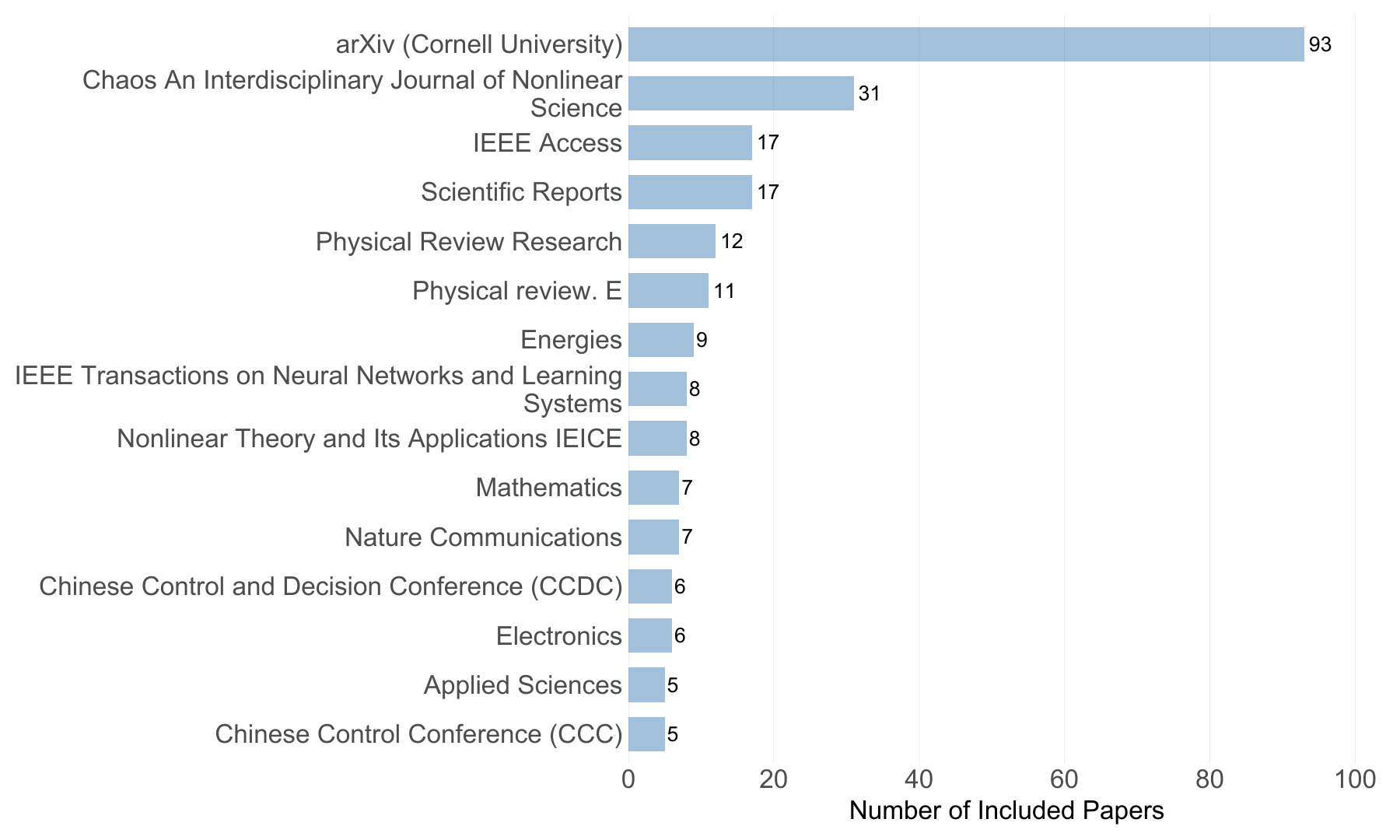}
\caption[Leading publication outlets]{\textbf{Leading publication outlets.} The bars rank
the 15 leading journals, conference proceedings, and repositories
by the number of included records. Outlet names follow OpenAlex.
When OpenAlex indexes a preprint and the subsequent journal article
separately, the same study contributes to two outlets.}
\label{fig:publication-outlet}
\end{figure}

China accounts for the most publications, followed by the United
States (Appendix Figure~\ref{fig:countries}). International
collaboration was more frequent among papers attributed to Germany
(18 of 43) than among those attributed to Japan (4 of 57). The
country could not be determined for 91 records.

\subsection{Forecasting domains and applications}

\noindent\emph{RQ2: Which forecasting domains are most frequently studied, and how prominent are synthetic benchmarks compared with real-world applications?}\par\smallskip

Synthetic and benchmark data form the largest single category in
Figure~\ref{fig:forecast-domains}, with 258 records (35.5\%). Taken
together, however, studies with an identifiable application account
for just over half of the literature (368 records, 50.7\%). For the
remaining 100 records, the title and abstract give insufficient
information to identify the target (Appendix Table~\ref{tab:forecast-domains}).

\begin{figure}[H]
\centering
\includegraphics[width=\linewidth]{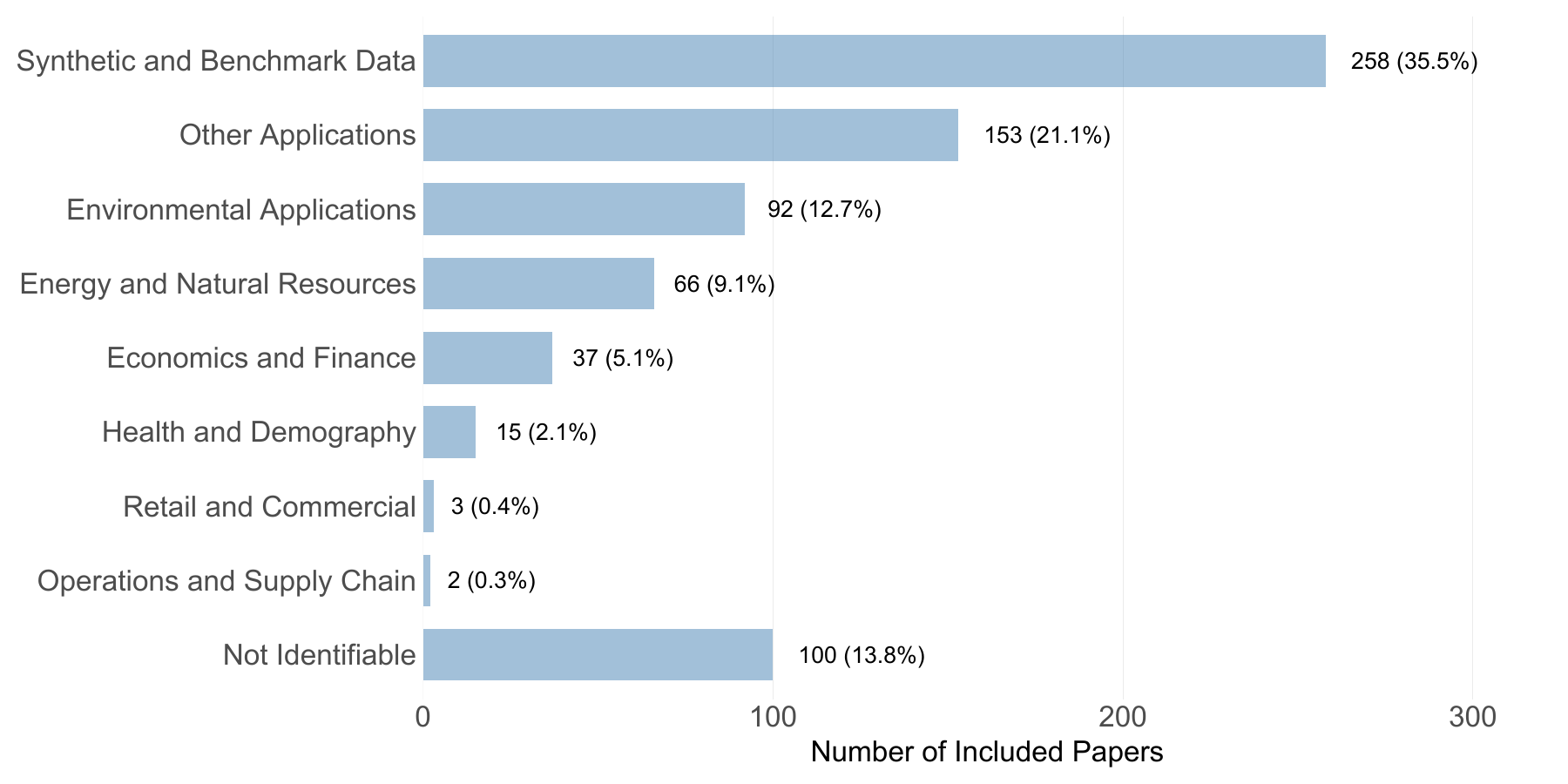}
\caption[Primary forecasting domains]{\textbf{Primary forecasting domains} of the 726
included records. The labels beside the bars give the number of records
in each domain and the corresponding percentage of all 726 records.
Each record counts once, according to the main forecasting target in
the title and abstract. Studies that report both benchmark results
and an application count under the application. \textit{Not Identifiable}
denotes records for which the target could not be determined.}
\label{fig:forecast-domains}
\end{figure}

Among the six named application domains, environmental applications
are the most common, followed by energy and natural resources.
Together they account for 158 papers, or more than two in five studies
with an identifiable application. Almost as many papers
fall under \textit{Other Applications}. The size of this category
reflects the diversity of targets it covers, from traffic flow to
industrial processes.

The 35.5\% share measures how often benchmarks are the primary focus
of a paper. Their use in applied studies is harder to see in the
domain counts. \citet{SinhaLucheroni2024} evaluated a time-varying
ESN on both the Mackey--Glass series and electricity demand in Spain.
\citet{Ahmad2023} tested their ESN on the Lorenz and Mackey--Glass
series and on a water quality indicator from a wastewater treatment
process. Under the classification rule in
Table~\ref{tab:forecasting_domains}, the first study counts toward
energy and the second toward environmental applications. Neither
contributes to the benchmark count.

For applied forecasters, the number of records in a domain can also
overstate the evidence available for a particular task. Two of the
three records in retail and commercial forecasting are versions of
the same study. \citet{Manno2021} first reported their forecasts
of call center arrivals in a preprint and subsequently published
the study in \textit{Soft Computing} \citep{Manno2023}. The remaining
study, by \citet{Wang2024}, uses Eurostat data on tourism occupancy. In operations
and supply chains, both \citet{Tan2021} and \citet{Jayaprakash2023}
forecast container throughput at ports. A researcher interested in
inventory demand would therefore find little direct guidance even
within the relevant domain.

The 37 records in economics and finance (5.1\%) illustrate how widely
forecast horizons and data availability can vary within one domain.
In a preprint, \citet{Ballarin2025} use the same reservoir state
to forecast stock returns 10, 30, and 60 minutes ahead.
\citet{Ballarin2024} combine indicators observed at different
frequencies to forecast quarterly growth in U.S. gross domestic
product. For a forecaster of quarterly
output, the value of an ESN may depend on how well it incorporates
monthly indicators as they become available over the course of the
quarter.

Benchmark experiments offer a controlled setting for comparing the
recursive and direct strategies discussed in Section~\ref{sec:esn}.
On a simulated series, researchers can trace how errors accumulate
as the ESN feeds forecasts back into the reservoir and test whether a
separate readout for each horizon reduces those errors. Whether the
same strategy works better for output growth remains an empirical
question.

A comparison over successive quarters could use the data available
on each release date. Alongside an autoregressive forecast based on
past output alone, a linear model could use the same monthly indicators
as the ESN. Comparing errors at each horizon would help separate the
value of more timely information from the contribution of the reservoir
and show whether any gains persist beyond the next quarter.

\subsection{Research themes and thematic structure}

\noindent\emph{RQ3: What are the main research themes in the literature on forecasting with ESNs and other RC methods, and how are these themes interconnected?}\par\smallskip

All six papers at the top of the citation ranking address the
prediction of chaotic systems. The study by \citet{JaegerHaas2004}
stands out in Figure~\ref{fig:most-cited-papers}, with 3,821 citations
compared with 307 for the next paper. In that study,
\citet{Pathak2018} combine a mechanistic model of the system with
a reservoir computer trained on observations. The other four papers examine
optical reservoirs \citep{Rafayelyan2020}, connections to vector
autoregression \citep{Bollt2021}, prediction over long horizons
\citep{Fan2020}, and the behavior of a multiscale Lorenz system
\citep{Chattopadhyay2020}.

\begin{figure}[H]
\centering
\includegraphics[width=0.86\linewidth]{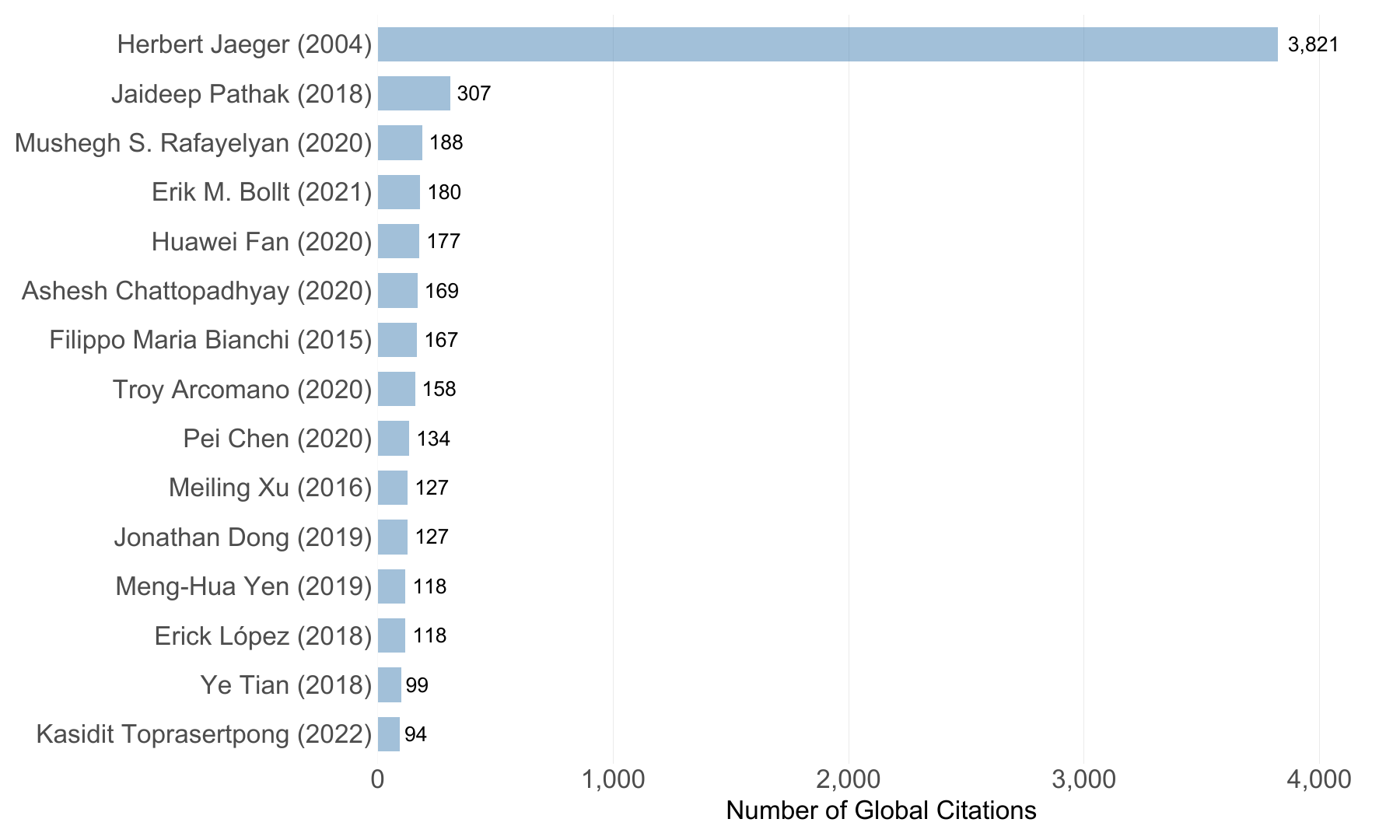}
\caption[Most cited publications]{\textbf{Most cited publications} in the review. The bars
rank the 15 papers with the most citations in OpenAlex. Each label on
the left gives the first author and publication year. The number beside
each bar includes citations from outside the review. Counts are
unadjusted for publication year or field.
Table~\ref{tab:most-cited-papers} gives the full titles.}
\label{fig:most-cited-papers}
\end{figure}

The two most common application domains also feature prominently
in the citation ranking. Five of the 15 most cited papers concern
energy or environmental forecasting. \citet{Bianchi2015} use ESNs
to forecast electricity demand over short horizons.
\citet{Arcomano2020} develop a model for global atmospheric
forecasting. Studies of rainfall \citep{Yen2019}, wind power
\citep{Lopez2018}, and streamflow \citep{Tian2018} also appear
in the ranking (Appendix Table~\ref{tab:most-cited-papers}).

Citation counts tell us little about the prevalence of a forecasting
task. For example, \citet{JaegerHaas2004} also studied wireless
communication, and the citation count does not distinguish between
the two contributions.

Keywords give a broader view of the topics addressed across all 726
records. The most frequent keywords in Figure~\ref{fig:keywords-concepts}
are \textit{reservoir computing}, \textit{echo state networks}, and
\textit{time series forecasting}. Their prominence largely follows
from the search terms. More revealing is the frequency of
\textit{chaotic time series prediction}, which occurs 98 times.
The Lorenz system and the Mackey--Glass series both rank among the
15 leading keywords, whereas no individual application such as load
forecasting or stock price prediction appears in that list
(Appendix Table~\ref{tab:keywords-concepts}).

\begin{figure}[H]
\centering
\includegraphics[width=\linewidth]{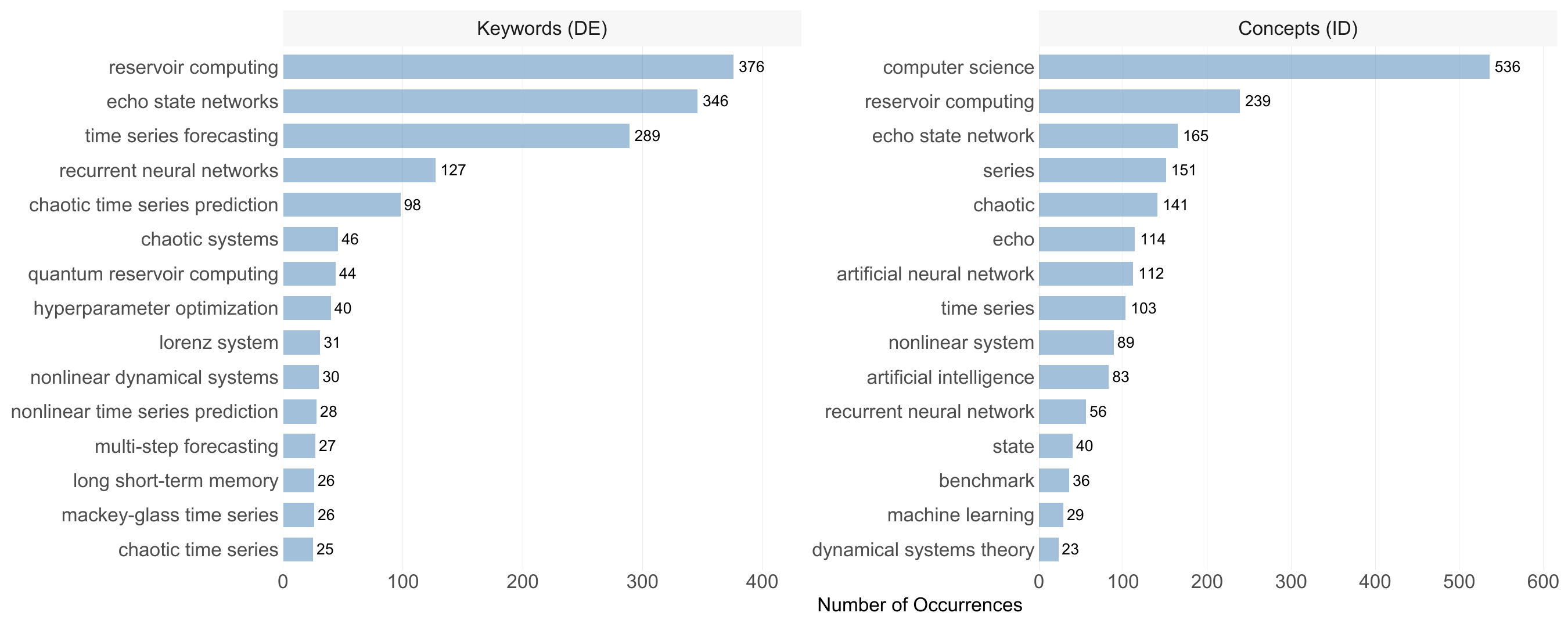}
\caption[Most frequent keywords and OpenAlex concepts]{\textbf{Most frequent keywords and OpenAlex concepts.}
The left panel ranks the 15 most frequent keywords (DE) and the right
panel the 15 most frequent concepts (ID). Bar lengths show how often each
term occurs across the 726 included records.
A record can contribute several terms to either list. The panels use
different horizontal scales.}
\label{fig:keywords-concepts}
\end{figure}

Two features of the literature help explain why applications are
less visible in the keyword ranking than in the domain counts.
First, a benchmark such as the Mackey--Glass series can give rise to
the same keyword in studies of very different applications. Second,
work within one domain is spread across several targets. The 92
environmental records, for instance, include forecasts of rainfall,
wind speed, and river flow. Each of these terms captures only part
of the work in that domain.

The broader OpenAlex concepts provide little additional detail about
the targets. The most frequent concept, \textit{computer science},
covers much of the literature, while labels such as \textit{series}
and \textit{state} have little meaning in isolation. For a forecaster
seeking evidence on a specific application, the combination of terms
in a paper is more informative than the rank of any one term.

The thematic map in Figure~\ref{fig:thematic-map} groups keywords
that frequently appear together. Two of the larger groups illustrate
how the emphasis varies across the literature. The group around
\textit{reservoir computing} connects chaotic prediction with the
Lorenz system and nonlinear dynamics. The group around \textit{echo state networks} brings
together hyperparameter optimization and forecasting several steps
ahead. Within this group, \textit{load forecasting} ranks eighth,
even though it falls outside the 15 leading keywords overall
(Appendix Table~\ref{tab:thematic-keywords}).

For electricity demand, the link between tuning and forecast horizon
raises a practical question. A reservoir tuned to forecast load one
hour ahead may also be used to predict demand throughout the next
day. Comparing the errors at each horizon before and after tuning
the model specifically for that horizon would show whether the extra
estimation effort is worthwhile.

\begin{figure}[H]
\centering
\includegraphics[width=\linewidth]{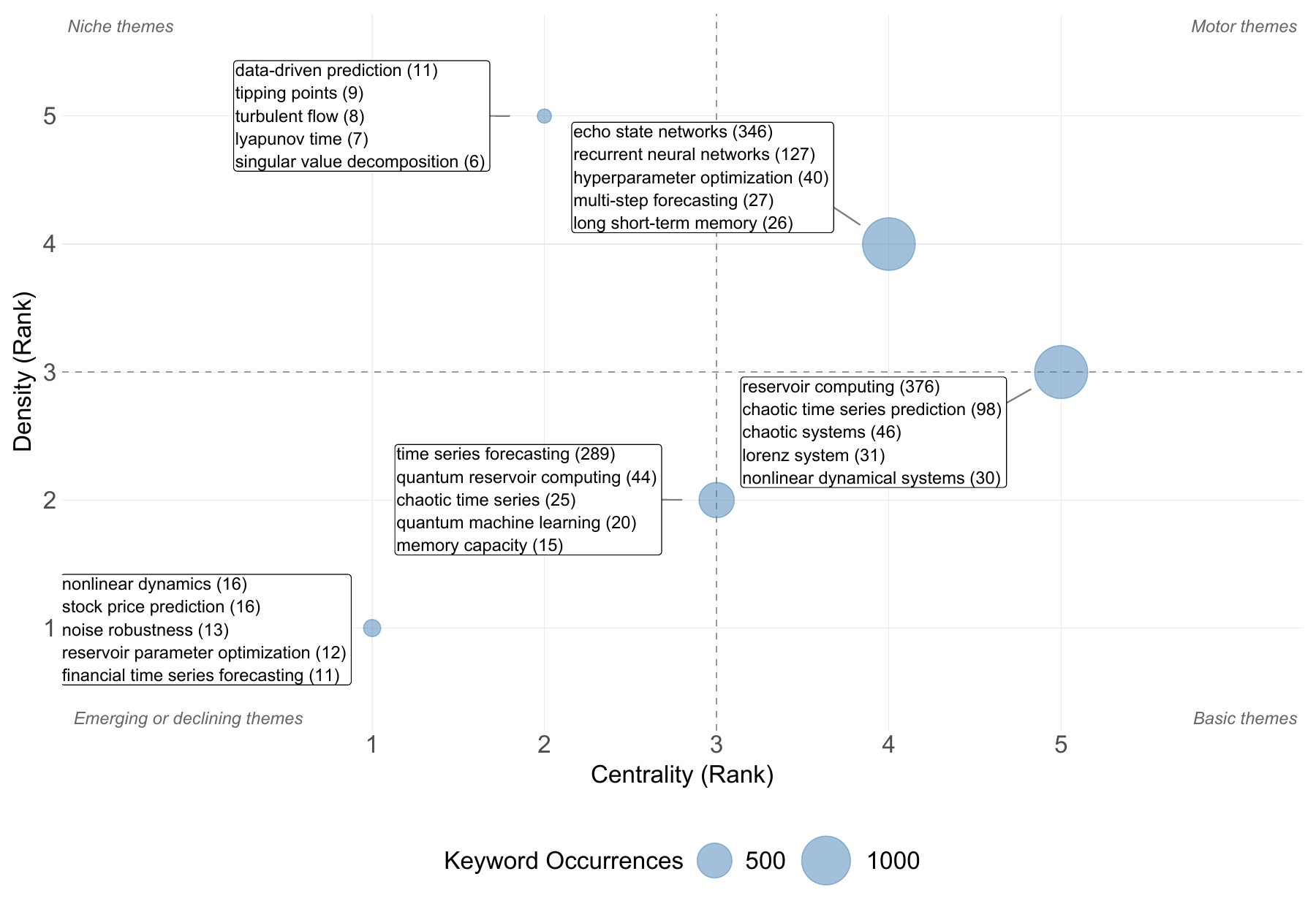}
\caption[Thematic map of keyword co-occurrences]{\textbf{Thematic map of keyword co-occurrences.}
Each circle represents a group of keywords that tend to appear
together. The horizontal axis ranks groups by the strength of their
links to other groups (centrality) and the vertical axis by the
strength of links within each group (density). Circle area reflects
the total number of keyword occurrences in the group. Each label
lists the five most frequent keywords and their counts. The map
combines all years, so the quadrants do not show changes over time.}
\label{fig:thematic-map}
\end{figure}

Stock price prediction and financial time series forecasting form
a smaller group with relatively few links to the other themes.
Here, the choice of reservoir parameters appears alongside robustness
to noise. For financial applications this suggests examining how
sensitive forecasts are to the choice of parameters when the data
become more volatile.

The position of this group in the lower left quadrant gives no
indication of whether interest in financial forecasting is growing
or declining, since the map pools all years. The boundaries between
groups also varied across runs, so these associations are exploratory.

\endgroup

\section{Summary and concluding remarks} \label{sec:summary}

This review combines a technical taxonomy of ESNs with a descriptive
analysis of forecasting research using ESNs and related RC methods.
The OpenAlex search and screening procedure yielded 726 included
records spanning 2004--2026. The corpus is weighted toward recent work:
589 records, or 81.1\%, were published from 2020 onward. Annual
inclusions reached 124 in 2024 and 117 in 2025. The 74 records from
2026 cover only the period through September~30, so that count does
not establish a further full-year decline.

The findings point to a substantial role for benchmarks and nonlinear
dynamics. Synthetic and benchmark data are the primary forecasting
domain in 258 records (35.5\%), and chaotic prediction is prominent
in both the keyword and citation rankings. Substantive applications
are nevertheless an important part of the corpus. Environmental
applications and energy and natural resources together account for
158 records (21.8\%), while the broad category of other applications
contains another 153 records (21.1\%). Finance and health are represented
more modestly, and very few retrieved records focus primarily on retail
or supply-chain forecasting. These differences describe the composition
of this review's corpus; they do not measure the suitability of ESNs
for a domain or their adoption outside published research.

The bibliometric results show a field distributed across several
research communities. Physics and nonlinear-dynamics outlets appear
alongside engineering and neural-network journals, and arXiv is the
most frequent indexed source. Highly cited publications include both
methodological work on chaotic systems and studies of electricity,
atmospheric, rainfall, wind-power, and streamflow forecasting. This
combination helps explain why a broad RC search is useful, but also why
the resulting literature should not be treated as a homogeneous set
of ESN applications.

The taxonomy clarifies how to compare models within this literature.
Formulation, architecture, topology, readout training, hyperparameter
selection, and forecasting strategy are distinct dimensions that can
be combined. Titles, abstracts, and keywords alone do not provide
enough information to identify these combinations reliably. For
example, a paper may describe a deep ESN without stating whether its
units use leakage or how the readout was trained. Counting only
explicit mentions would understate the use of these features, while
assuming default settings would introduce unsupported classifications.
Reliable estimates of how often particular ESN variants are used
therefore require a review of the full papers.

Several limitations define the reach of the results. Coverage depends
on a single bibliographic source, the search terms, English-language
metadata, and the availability of abstracts. Strict screening may
exclude relevant work whose forecasting contribution is poorly
described, and separate publication versions are not consolidated.
The primary domain could not be identified for 100 included records
(13.8\%). Screening and domain coding also lack a documented independent
agreement assessment. Finally, the saved thematic partition was not
reproduced in the verification run, so conclusions about individual
clusters remain provisional. These constraints matter when interpreting
the counts as a picture of the wider research field.

A next step is a full-text review guided by the six-dimensional
taxonomy, with independently checked coding and explicit treatment of
publication versions. Such a review could connect model choices to
forecasting targets, data characteristics, horizons, and evaluation
protocols. Comparative work would also benefit from reporting
chronological training and test splits, tuning procedures, variation
across reservoir initializations, suitable forecasting baselines, and
computational cost. Those details are needed to assess whether results
obtained on benchmarks carry over to substantive applications. The
present review supplies the descriptive foundation for that work:
an expanding literature with a strong benchmark component and a broad,
but unevenly represented, range of forecasting applications.

\newpage

\section*{Appendix} \label{sec:appendix}

\subsection*{A.1 Reservoir formulation, architecture and topology}

\noindent\textit{Leaky-integrator ESN}\\*[3pt]
The leaky-integrator update \citep{Jaeger2007} is closely related to
simple exponential smoothing. Rewriting the state recursion as

\begin{equation}
\mathbf{x}_t = \alpha \tilde{\mathbf{x}}_t + (1-\alpha)\mathbf{x}_{t-1},
\label{eq:leaky-exp-smoothing}
\end{equation}

shows that the current reservoir state is a convex combination of the
new candidate state \(\tilde{\mathbf{x}}_t\) and the previous state
\(\mathbf{x}_{t-1}\). This has exactly the same form as simple
exponential smoothing, where the current smoothed value is obtained by
combining the most recent observation with the previous smoothed
estimate. In the ESN setting, however, the quantity being smoothed is
not the raw observed series, but the nonlinear candidate activation
produced by the reservoir. Thus, leakage can be interpreted as applying
exponential smoothing separately to each reservoir unit after the
nonlinear recurrent transformation. As a consequence, the leaky update
acts as a discrete-time low-pass filter that attenuates rapid
fluctuations in the candidate activations while preserving slower
components.

This connection becomes more transparent by unfolding the recursion. For
simplicity, suppose that \(\mathbf{x}_0=\mathbf{0}\). Repeated
substitution yields

\begin{subequations}
\begin{align}
\mathbf{x}_{1} &= \alpha \tilde{\mathbf{x}}_{1} + (1-\alpha)\mathbf{x}_{0}, \label{eq:alpha1} \\
\mathbf{x}_{2} &= \alpha \tilde{\mathbf{x}}_{2} + \alpha(1-\alpha)\tilde{\mathbf{x}}_{1} + (1-\alpha)^2 \mathbf{x}_{0}, \label{eq:alpha2} \\
\mathbf{x}_{3} &= \alpha \tilde{\mathbf{x}}_{3} + \alpha(1-\alpha)\tilde{\mathbf{x}}_{2} + \alpha(1-\alpha)^2 \tilde{\mathbf{x}}_{1} + (1-\alpha)^3 \mathbf{x}_{0}, \label{eq:alpha3} \\
&\ \vdots \nonumber \\
\mathbf{x}_{T} &= \sum_{j=0}^{T-1} \alpha (1-\alpha)^j \tilde{\mathbf{x}}_{T-j} + (1-\alpha)^T \mathbf{x}_{0}. \label{eq:alphaT}
\end{align}
\end{subequations}

Hence, the reservoir state at time \(T\) is an exponentially weighted
average of past candidate states, with the largest weights assigned to
the most recent activations and geometrically decreasing weights
assigned to older ones. The leakage rate \(\alpha\) controls the rate of
this decay. When \(\alpha\) is large, the weights are concentrated on
recent candidate states, so the reservoir reacts quickly and exhibits
relatively little smoothing. When \(\alpha\) is small, the decay is
slower, so past candidate states continue to influence \(\mathbf{x}_t\)
over a longer horizon, resulting in stronger smoothing and a longer
effective memory.

This exponential-smoothing interpretation helps explain why
leaky-integrator ESNs can perform well for slowly varying or noisy time
series. By maintaining an exponentially decaying trace of past nonlinear
activations, the reservoir can encode temporal information over multiple
time steps without altering the reservoir architecture itself. At the
same time, because each candidate state \(\tilde{\mathbf{x}}_t\) depends
on both the current input and the recurrent reservoir dynamics, the
resulting state evolution is substantially richer than classical
exponential smoothing applied directly to the observed data.

\medskip\noindent\textit{Deep ESN}\\*[3pt]
A deep ESN extends the standard single-reservoir architecture by
stacking several reservoir layers. Instead of mapping the input directly
into one recurrent reservoir, the state of each reservoir layer is
driven by the representation produced by the previous layer. This
creates a hierarchy of recurrent dynamical systems, while retaining the
key reservoir-computing principle that the recurrent weights are fixed
and only the readout is trained
\citep{GallicchioMicheli2017ESP, GallicchioMicheliPedrelli2017, Gallicchio2018}.

Let \(L\) denote the number of reservoir layers, and let
\(\mathbf{x}^{(\ell)}_t \in \mathbb{R}^{N_\ell}\) be the state of
reservoir layer \(\ell = 1,\ldots,L\). A simple leaky deep ESN can be
written as

\begin{align}
\tilde{\mathbf{x}}^{(1)}_t
&= \tanh\!\left(
\mathbf{W}^{\mathrm{in},(1)} \mathbf{u}_t
+ \mathbf{W}^{(1)} \mathbf{x}^{(1)}_{t-1}
\right), \\
\mathbf{x}^{(1)}_t
&= (1-\alpha^{(1)})\mathbf{x}^{(1)}_{t-1}
+ \alpha^{(1)}\tilde{\mathbf{x}}^{(1)}_t,
\end{align} for the first reservoir layer, and \begin{align}
\tilde{\mathbf{x}}^{(\ell)}_t
&= \tanh\!\left(
\mathbf{W}^{\mathrm{in},(\ell)} \mathbf{x}^{(\ell-1)}_t
+ \mathbf{W}^{(\ell)} \mathbf{x}^{(\ell)}_{t-1}
\right), \\
\mathbf{x}^{(\ell)}_t
&= (1-\alpha^{(\ell)})\mathbf{x}^{(\ell)}_{t-1}
+ \alpha^{(\ell)}\tilde{\mathbf{x}}^{(\ell)}_t,
\end{align}

for the subsequent layers \(\ell = 2,\ldots,L\). Here,
\(\mathbf{W}^{\mathrm{in},(1)}\) maps the external input into the first
reservoir, while \(\mathbf{W}^{\mathrm{in},(\ell)}\) maps the state of
layer \(\ell-1\) into layer \(\ell\). The matrices
\(\mathbf{W}^{(\ell)}\) are the recurrent reservoir matrices within each
layer, and \(\alpha^{(\ell)}\) denotes the leakage rate of layer
\(\ell\).

The readout can be trained from the concatenation of all reservoir
states, \begin{equation}
\mathbf{y}_t = \mathbf{W}^{\mathrm{out}} [1;\mathbf{x}^{(1)}_t;\mathbf{x}^{(2)}_t;\ldots;\mathbf{x}^{(L)}_t;\mathbf{u}_t].
\end{equation}

This formulation shows that the deep ESN preserves the fixed-reservoir
and trained-readout structure of the basic ESN, but expands the state
representation by combining multiple recurrent layers. The motivation is
that different layers may encode temporal information at different
levels of abstraction or over different effective time scales
\citep{GallicchioMicheliPedrelli2017, Gallicchio2018}.

\medskip\noindent\textit{Modular/Cluster ESN}\\*[3pt]
Modular or clustered ESNs modify the internal organization of the
reservoir by partitioning reservoir units into groups. Compared with a
fully random sparse reservoir, a modular reservoir typically has
stronger or denser connections within groups and weaker or sparser
connections between groups. This creates a structured reservoir topology
that can support local processing within modules while still allowing
information exchange between them. Related ideas appear in modular ESN
systems for time series prediction, modular reservoir-computing
networks, and highly clustered or scale-free reservoir designs
\citep{Babinec2012, WaegemanAntoneloWyffelsSchrauwen2009, DengZhang2006}.

Let the reservoir state be decomposed into \(K\) modules,

\begin{equation}
\mathbf{x}_t =
[
\mathbf{x}^{(1)}_t;
\mathbf{x}^{(2)}_t;
\ldots;
\mathbf{x}^{(K)}_t
],
\end{equation}

where \(\mathbf{x}^{(k)}_t\) denotes the state of module \(k\). The
recurrent reservoir matrix can then be written as a block matrix,

\begin{equation}
\mathbf{W}
=
\begin{bmatrix}
\mathbf{W}^{(1,1)} & \mathbf{W}^{(1,2)} & \cdots & \mathbf{W}^{(1,K)} \\
\mathbf{W}^{(2,1)} & \mathbf{W}^{(2,2)} & \cdots & \mathbf{W}^{(2,K)} \\
\vdots & \vdots & \ddots & \vdots \\
\mathbf{W}^{(K,1)} & \mathbf{W}^{(K,2)} & \cdots & \mathbf{W}^{(K,K)}
\end{bmatrix}.
\end{equation}

The diagonal blocks \(\mathbf{W}^{(k,k)}\) encode recurrent connections
within modules. The off-diagonal blocks \(\mathbf{W}^{(k,\ell)}\),
\(k \neq \ell\), describe connections between modules.
A modular reservoir often assumes that within-module
connections are denser or stronger than between-module connections.

A corresponding state update for module \(k\) can be written as

\begin{equation}
\mathbf{x}^{(k)}_t
=
\tanh\!\left(
\mathbf{W}^{\mathrm{in},(k)}\mathbf{u}_t
+
\mathbf{W}^{(k,k)}\mathbf{x}^{(k)}_{t-1}
+
\sum_{\ell \neq k}
\mathbf{W}^{(k,\ell)}\mathbf{x}^{(\ell)}_{t-1}
\right),
\qquad k=1,\ldots,K.
\end{equation}

If there are no or very few off-diagonal connections, the modules
operate almost independently. If the off-diagonal blocks are nonzero,
information can flow between modules, but the reservoir still retains a
clustered structure.

The readout is usually trained from the combined modular state,

\begin{equation}
\mathbf{y}_t
=
\mathbf{W}^{\mathrm{out}}
[1;\mathbf{x}^{(1)}_t;\ldots;\mathbf{x}^{(K)}_t;\mathbf{u}_t].
\end{equation}

This formulation highlights the main idea of modular or clustered ESNs:
the reservoir is not treated as one homogeneous random graph, but as a
structured set of interacting sub-reservoirs. Such a design can be
interpreted as an architectural or topological bias that may be useful
when the target process contains partially separable components,
multiple regimes, or temporal patterns with different memory
requirements \citep{Babinec2012, DengZhang2006}.

\medskip\noindent\textit{Cycle/Ring ESN}\\*[3pt]
Cycle or ring reservoirs replace the random recurrent topology of the
standard ESN with a deterministic loop structure. The simplest version
is a simple cycle reservoir, in which each reservoir unit receives
recurrent input from exactly one predecessor, and the final unit feeds
back into the first \citep{RodanTino2011}. \citet{RodanTino2012} show that such simple
deterministic reservoirs, especially when extended with regular jumps,
can achieve competitive performance on temporal tasks while using a
highly constrained recurrent structure.

Let \(x_{i,t}\) denote the state of reservoir unit \(i=1, \ldots, N_x\),
and define the predecessor of unit \(i\) cyclically, so that unit \(1\)
receives recurrent input from unit \(N_x\). A simple cycle reservoir can
be written as

\begin{equation}
x_{i,t}
=
\tanh\!\left(
\mathbf{w}_{\mathrm{in},i}^{\top}\mathbf{u}_t
+
w_c x_{i-1,t-1}
\right),
\qquad i=1,\ldots,N_x,
\end{equation}

where \(x_{0,t-1} \equiv x_{N_x,t-1}\). The scalar \(w_c\) is the cycle
weight, which is usually shared across the recurrent loop, and
\(\mathbf{w}_{\mathrm{in},i} \in \mathbb{R}^{N_u}\) denotes the input
weight vector for unit \(i\). In matrix
form, this corresponds to a recurrent matrix \(\mathbf{W}\) with nonzero
entries only on the cycle connections.

A common extension is the cycle reservoir with regular jumps. In this
case, additional deterministic shortcut connections are added at fixed
jump lengths. A simple representation is

\begin{equation}
x_{i,t}
=
\tanh\!\left(
\mathbf{w}_{\mathrm{in},i}^{\top}\mathbf{u}_t
+
w_c x_{i-1,t-1}
+
\sum_{r=1}^{R} w_{j,r} x_{i-j_r,t-1}
\right),
\end{equation}

where \(j_r\) denotes the \(r\)-th jump length and \(w_{j,r}\) its
corresponding jump weight, again using cyclic indexing. These jump
connections increase the diversity of recurrent interactions while
preserving a deterministic and easily reproducible reservoir topology.

The output layer is trained in the usual ESN manner,

\begin{equation}
\mathbf{y}_t
=
\mathbf{W}^{\mathrm{out}}
[1;\mathbf{x}_t;\mathbf{u}_t].
\end{equation}

Thus, the cycle/ring ESN keeps the standard fixed-reservoir and
trained-readout structure, but replaces the random recurrent graph with
a simple deterministic topology. This makes cycle reservoirs useful as a
transparent baseline for studying how much of ESN performance depends on
random connectivity as opposed to the general reservoir-computing
mechanism itself \citep{RodanTino2012}.

\subsection*{A.2 Readout training methods}

This section summarizes common readout-training methods used
in ESNs. In all cases, the input and recurrent reservoir weights are
kept fixed, and only the readout weights are estimated. Let
\(\mathbf{X}\) denote the readout design matrix, whose rows contain the
concatenated readout features \([1;\mathbf{x}_t;\mathbf{u}_t]\), and let
\(\mathbf{y}\) denote the corresponding univariate response vector. The
ESN readout can then be written as

\begin{equation}
\hat{\mathbf{y}} = \mathbf{X}(\mathbf{W}^{\mathrm{out}})^\top.
\end{equation}

For a univariate output, \(\mathbf{W}^{\mathrm{out}}\) is a row vector
and \((\mathbf{W}^{\mathrm{out}})^\top\) is the corresponding
coefficient vector. For multivariate outputs,
\(\mathbf{W}^{\mathrm{out}}\) is a matrix, and the same training
principles apply column-wise or in matrix form.

\medskip\noindent\textit{Ridge regression}\\*[3pt]
Ridge regression is one of the most common readout-training methods in
ESNs because reservoir states are often high-dimensional and strongly
correlated. Compared with ordinary least squares, ridge regression adds
an \(L_2\) penalty to shrink the readout weights and stabilize the
solution. The method originates in the work of \citet{HoerlKennard1970}
and is widely used for linear models with multicollinearity.

For a univariate output, the ridge readout solves

\begin{equation}
\widehat{\mathbf{W}}^{\mathrm{out}}_{\mathrm{ridge}}
=
\arg\min_{\mathbf{W}^{\mathrm{out}}}
\left\{
\|\mathbf{y}-\mathbf{X}(\mathbf{W}^{\mathrm{out}})^\top\|_2^2
+
\lambda \|\mathbf{W}^{\mathrm{out}}\|_2^2
\right\},
\end{equation}

where \(\lambda \geq 0\) is the regularization parameter. The
closed-form solution can be written as

\begin{equation}
(\widehat{\mathbf{W}}^{\mathrm{out}}_{\mathrm{ridge}})^\top
=
(\mathbf{X}^\top \mathbf{X}+\lambda \mathbf{I})^{-1}
\mathbf{X}^\top \mathbf{y}.
\end{equation}

When \(\lambda=0\), ridge regression reduces to ordinary least squares,
provided that the inverse exists. For \(\lambda>0\), the penalty reduces
the variance of the readout estimator and helps avoid unstable solutions
when the readout design matrix is ill-conditioned. This makes ridge
regression a natural baseline for ESN readout training
\citep{Lukosevicius2012}.

\medskip\noindent\textit{LASSO}\\*[3pt]
The LASSO (least absolute shrinkage and selection operator) replaces the
\(L_2\) penalty of ridge regression with an \(L_1\) penalty. It was
introduced by \citet{Tibshirani1996} as a method for simultaneous
shrinkage and variable selection in linear regression. In the ESN
context, this means that the method can shrink some readout weights
exactly to zero, thereby selecting a subset of reservoir features for
prediction.

For a univariate output, the LASSO readout solves

\begin{equation}
\widehat{\mathbf{W}}^{\mathrm{out}}_{\mathrm{lasso}}
=
\arg\min_{\mathbf{W}^{\mathrm{out}}}
\left\{
\frac{1}{2}\|\mathbf{y}-\mathbf{X}(\mathbf{W}^{\mathrm{out}})^\top\|_2^2
+
\lambda \|\mathbf{W}^{\mathrm{out}}\|_1
\right\},
\end{equation}

where \(\lambda \geq 0\) controls the strength of the sparsity penalty.
The \(L_1\) penalty encourages sparse readout weights, which can be
useful when the reservoir contains many redundant or weakly informative
units. In contrast to ridge regression, the LASSO does not generally
have a simple closed-form solution and is typically estimated using
numerical optimization algorithms such as coordinate descent
\citep{Friedman2010}. In ESN applications, LASSO-type penalties are used to reduce readout complexity
and improve interpretability by identifying a smaller set of relevant
reservoir features \citep{QiaoWangYang2019}.

\medskip\noindent\textit{Elastic net}\\*[3pt]
Elastic net regularization combines the \(L_1\) penalty of the LASSO
with the \(L_2\) penalty of ridge regression. It was introduced by
\citet{ZouHastie2005} to address settings with many and strongly
correlated predictors, where the LASSO may select only one variable from
a group of correlated variables while ignoring the others. This
situation is relevant for ESNs because reservoir states are often highly
correlated.

For a univariate output, the elastic net readout solves

\begin{equation}
\widehat{\mathbf{W}}^{\mathrm{out}}_{\mathrm{EN}}
=
\arg\min_{\mathbf{W}^{\mathrm{out}}}
\left\{
\frac{1}{2}\|\mathbf{y}-\mathbf{X}(\mathbf{W}^{\mathrm{out}})^\top\|_2^2
+
\lambda
\left(
\gamma \|\mathbf{W}^{\mathrm{out}}\|_1
+
\frac{1-\gamma}{2}\|\mathbf{W}^{\mathrm{out}}\|_2^2
\right)
\right\},
\end{equation}

where \(\lambda \geq 0\) controls the overall strength of regularization
and \(\gamma \in [0,1]\) controls the balance between the \(L_1\) and
\(L_2\) parts of the penalty. When \(\gamma=1\), the estimator
corresponds to the LASSO; when \(\gamma=0\), it becomes ridge-type
shrinkage.

In ESN readout training, the elastic net provides a compromise between
sparse selection and coefficient shrinkage. The \(L_1\) part can set
unimportant readout weights to zero, while the \(L_2\) part stabilizes
estimation in the presence of correlated reservoir states. This makes
elastic net readouts attractive when the reservoir generates many
related features and the goal is to obtain a readout that is both
regularized and partially sparse \citep{XuHan2016}.

\medskip\noindent\textit{Recursive least squares}\\*[3pt]
Recursive least squares (RLS) is an online or sequential alternative to
batch least-squares training. Instead of estimating the readout once
from the complete design matrix \(\mathbf{X}\), RLS updates the readout
weights as new observations arrive. This makes it useful for streaming
data, adaptive forecasting, or settings in which the relationship
between reservoir states and outputs may change over time. RLS is a
standard adaptive-filtering method and is closely related to recursive
weighted least squares and Kalman-filter-style updates
\citep{Haykin2002, Jaeger2003}.

In the RLS setting, let \(\mathbf{r}_t=[1;\mathbf{x}_t;\mathbf{u}_t]\)
denote the readout feature vector observed at time \(t\), corresponding
to one row of \(\mathbf{X}\). Let
\(\widehat{\mathbf{W}}^{\mathrm{out}}_{t-1}\) be the readout weight row
vector available before observing \(y_t\). The one-step prediction is

\begin{equation}
\hat{y}_t
=
\widehat{\mathbf{W}}^{\mathrm{out}}_{t-1}\mathbf{r}_t,
\end{equation}

with prediction error

\begin{equation}
e_t
=
y_t-\hat{y}_t.
\end{equation}

The RLS gain vector is given by

\begin{equation}
\mathbf{k}_t
=
\frac{\mathbf{P}_{t-1}\mathbf{r}_t}
{\lambda_f + \mathbf{r}_t^\top \mathbf{P}_{t-1}\mathbf{r}_t},
\end{equation}

where \(\mathbf{P}_{t-1}\) is the inverse covariance matrix and
\(\lambda_f \in (0,1]\) is a forgetting factor. The readout weights are
updated as

\begin{equation}
\widehat{\mathbf{W}}^{\mathrm{out}}_t
=
\widehat{\mathbf{W}}^{\mathrm{out}}_{t-1}
+
e_t \mathbf{k}_t^\top,
\end{equation}

and the inverse covariance matrix is updated by

\begin{equation}
\mathbf{P}_t
=
\lambda_f^{-1}
\left(
\mathbf{P}_{t-1}
-
\mathbf{k}_t \mathbf{r}_t^\top \mathbf{P}_{t-1}
\right).
\end{equation}

The forgetting factor \(\lambda_f\) controls how strongly older
observations influence the current readout. When \(\lambda_f=1\), all
past observations are weighted equally; when \(\lambda_f<1\), older
observations are exponentially downweighted. In ESNs, RLS and related
online update rules allow the readout to adapt sequentially while
preserving the fixed reservoir structure
\citep{Jaeger2003, YangQiaoAhmadNieWang2019}.

\clearpage
\subsection*{A.3 Review coding and supplementary results}

The following tables document the domain coding scheme and provide the detailed counts underlying the figures in Section~\ref{sec:results}.

\begingroup
\normalsize
\setlength{\LTcapwidth}{\linewidth}
\begin{longtable}{@{}C{13.5pt}@{\hspace{4pt}}p{98pt}@{}
  >{\raggedright\arraybackslash}p{160pt}@{\hspace{6pt}}
  >{\raggedright\arraybackslash}p{\dimexpr\linewidth-281.5pt\relax}@{}}
\toprule
\textbf{ID} & \textbf{Domain} & \textbf{Subdomain} & \textbf{Examples/Applications} \\
\midrule
\endfirsthead
\multicolumn{4}{l}{\tablename\ \thetable\ (continued)} \\
\toprule
\textbf{ID} & \textbf{Domain} & \textbf{Subdomain} & \textbf{Examples/Applications} \\
\midrule
\endhead
\multicolumn{4}{r}{Continued on next page} \\
\endfoot
\endlastfoot

1 & \makecell[tl]{\textbf{Economics and}\\\textbf{Finance}}
& Macroeconomy, labor markets, financial markets, banking and credit, insurance
& GDP, industrial production, inflation, unemployment, wages, stock prices and returns, volatility, exchange rates, interest rates \\

\midrule

2 & \makecell[tl]{\textbf{Retail and}\\\textbf{Commercial}}
& Retail demand, pricing and promotions, bookings and occupancy
& sales, SKU or store demand, promotion uplift, bookings, occupancy, revenue, customer arrivals \\

\midrule

3 & \makecell[tl]{\textbf{Operations and}\\\textbf{Supply Chain}}
& Demand planning, inventory, spare parts, warehousing, distribution, reverse logistics
& replenishment demand, inventory demand, intermittent demand, order volumes, shipment volumes, returns \\

\midrule

4 & \makecell[tl]{\textbf{Energy and}\\\textbf{Natural Resources}}
& Electricity, fossil fuels, renewables, extraction and production
& electricity load, electricity prices, power generation, oil, gas or coal demand and prices, wind, solar or hydropower generation \\

\midrule

5 & \makecell[tl]{\textbf{Environmental}\\\textbf{Applications}}
& Weather, climate, air quality, water and hydrology, environmental hazards
& temperature, precipitation, wind speed, air quality, river flow or level, drought, wildfire and flood indicators \\

\midrule

6 & \makecell[tl]{\textbf{Health and}\\\textbf{Demography}}
& Healthcare operations, public health, infectious disease, population dynamics
& hospital admissions, emergency-department arrivals, ICU occupancy, disease incidence, outbreaks, mortality, fertility, migration, aging \\

\midrule

7 & \makecell[tl]{\textbf{Synthetic and}\\\textbf{Benchmark Data}}
& Chaotic systems, nonlinear dynamical systems, simulated time series, domain-independent forecasting benchmarks
& Mackey--Glass, Lorenz, Rössler, Hénon and NARMA series, synthetic autoregressive processes, artificial or simulated chaotic data \\

\midrule

8 & \makecell[tl]{\textbf{Other}\\\textbf{Applications}}
& Industry and manufacturing, ICT and digital systems, transportation, agriculture, public sector, mixed applications
& production output, faults, remaining useful life, server load, internet traffic, traffic flow, crop yield, cross-domain studies \\

\midrule

9 & \textbf{Not Identifiable}
& Insufficient or ambiguous application information
& unspecified forecasting targets, generic time series, unidentified datasets \\*
\bottomrule
\caption[Forecasting domains and examples]{\textbf{Forecasting domains, subdomains, and examples.}
Each record receives one category based on the main forecasting target
in its title and abstract. An application takes precedence over a
benchmark. \textit{Other Applications} covers targets outside the six
named application domains and studies with no dominant application.
\textit{Not Identifiable} applies when the target is unclear.}
\label{tab:forecasting_domains} \\
\end{longtable}
\endgroup

\clearpage
\begin{table}[t]
\centering
\small
\setlength{\tabcolsep}{4pt}
\begin{tabular*}{\linewidth}{@{\extracolsep{\fill}}l*{10}{r}@{}}
\toprule
 & \multicolumn{5}{c}{\bfseries Annual}
 & \multicolumn{5}{c}{\bfseries Cumulative (since 2010)} \\
\cmidrule(lr){2-6} \cmidrule(lr){7-11}
 & & \multicolumn{2}{c}{\bfseries Included}
 & \multicolumn{2}{c}{\bfseries Excluded}
 & & \multicolumn{2}{c}{\bfseries Included}
 & \multicolumn{2}{c}{\bfseries Excluded} \\
\cmidrule(lr){3-4} \cmidrule(lr){5-6}
\cmidrule(lr){8-9} \cmidrule(lr){10-11}
{\bfseries Year}
 & {\bfseries Total} & {\bfseries n} & {\bfseries \%}
 & {\bfseries n} & {\bfseries \%}
 & {\bfseries Total} & {\bfseries n} & {\bfseries \%}
 & {\bfseries n} & {\bfseries \%} \\
\midrule\addlinespace[2.5pt]
2010 & 24 & 2 & 8.3\% & 22 & 91.7\% & 24 & 2 & 8.3\% & 22 & 91.7\% \\
2011 & 28 & 4 & 14.3\% & 24 & 85.7\% & 52 & 6 & 11.5\% & 46 & 88.5\% \\
2012 & 48 & 5 & 10.4\% & 43 & 89.6\% & 100 & 11 & 11.0\% & 89 & 89.0\% \\
2013 & 65 & 18 & 27.7\% & 47 & 72.3\% & 165 & 29 & 17.6\% & 136 & 82.4\% \\
2014 & 100 & 5 & 5.0\% & 95 & 95.0\% & 265 & 34 & 12.8\% & 231 & 87.2\% \\
2015 & 108 & 16 & 14.8\% & 92 & 85.2\% & 373 & 50 & 13.4\% & 323 & 86.6\% \\
2016 & 113 & 8 & 7.1\% & 105 & 92.9\% & 486 & 58 & 11.9\% & 428 & 88.1\% \\
2017 & 175 & 15 & 8.6\% & 160 & 91.4\% & 661 & 73 & 11.0\% & 588 & 89.0\% \\
2018 & 233 & 23 & 9.9\% & 210 & 90.1\% & 894 & 96 & 10.7\% & 798 & 89.3\% \\
2019 & 361 & 27 & 7.5\% & 334 & 92.5\% & 1,255 & 123 & 9.8\% & 1,132 & 90.2\% \\
2020 & 523 & 47 & 9.0\% & 476 & 91.0\% & 1,778 & 170 & 9.6\% & 1,608 & 90.4\% \\
2021 & 736 & 56 & 7.6\% & 680 & 92.4\% & 2,514 & 226 & 9.0\% & 2,288 & 91.0\% \\
2022 & 927 & 80 & 8.6\% & 847 & 91.4\% & 3,441 & 306 & 8.9\% & 3,135 & 91.1\% \\
2023 & 1,105 & 91 & 8.2\% & 1,014 & 91.8\% & 4,546 & 397 & 8.7\% & 4,149 & 91.3\% \\
2024 & 1,212 & 124 & 10.2\% & 1,088 & 89.8\% & 5,758 & 521 & 9.0\% & 5,237 & 91.0\% \\
2025 & 1,093 & 117 & 10.7\% & 976 & 89.3\% & 6,851 & 638 & 9.3\% & 6,213 & 90.7\% \\
2026 & 676 & 74 & 10.9\% & 602 & 89.1\% & 7,527 & 712 & 9.5\% & 6,815 & 90.5\% \\
\bottomrule
\end{tabular*}
\caption[Annual and cumulative screening counts and percentages]{\textbf{Annual and cumulative screening counts and percentages}
by publication year. Annual percentages use all screened records
published in the year shown. Cumulative percentages use all screened
records published from 2010 through that year. Both sets of columns
exclude the 89 earlier records, including 14 that met the
inclusion criteria. The 2026 counts cover January through September.}
\label{tab:screening-trend}
\end{table}

\begin{table}[t]
\centering
\begin{tabularx}{\linewidth}{@{}X r@{}}
\toprule
{\bfseries Publication Outlet} & {\bfseries n} \\
\midrule\addlinespace[2.5pt]
arXiv (Cornell University) & 93 \\
Chaos An Interdisciplinary Journal of Nonlinear Science & 31 \\
IEEE Access & 17 \\
Scientific Reports & 17 \\
Physical Review Research & 12 \\
Physical review. E & 11 \\
Energies & 9 \\
IEEE Transactions on Neural Networks and Learning Systems & 8 \\
Nonlinear Theory and Its Applications IEICE & 8 \\
Mathematics & 7 \\
Nature Communications & 7 \\
Chinese Control and Decision Conference (CCDC) & 6 \\
Electronics & 6 \\
Applied Sciences & 5 \\
Chinese Control Conference (CCC) & 5 \\
\bottomrule
\end{tabularx}
\caption[Publication counts by outlet]{\textbf{Publication counts for the 15 leading outlets.}
Journals, conference proceedings, and repositories are ranked together
by the number of included records (n). Outlet names follow OpenAlex.
Each record counts once, including separately indexed versions of
the same study.}
\label{tab:publication-outlets}
\end{table}

\begin{table}[t]
\centering
\begin{tabularx}{\linewidth}{@{}r X r @{\hspace{2em}} X r@{}}
\toprule
\textbf{ID}
& \textbf{Keywords (DE)}
& \textbf{n}
& \textbf{Concepts (ID)}
& \textbf{n} \\
\midrule\addlinespace[2.5pt]
1 & reservoir computing & 376 & computer science & 536 \\
2 & echo state networks & 346 & reservoir computing & 239 \\
3 & time series forecasting & 289 & echo state network & 165 \\
4 & recurrent neural networks & 127 & series & 151 \\
5 & chaotic time series prediction & 98 & chaotic & 141 \\
6 & chaotic systems & 46 & echo & 114 \\
7 & quantum reservoir computing & 44 & artificial neural network & 112 \\
8 & hyperparameter optimization & 40 & time series & 103 \\
9 & lorenz system & 31 & nonlinear system & 89 \\
10 & nonlinear dynamical systems & 30 & artificial intelligence & 83 \\
11 & nonlinear time series prediction & 28 & recurrent neural network & 56 \\
12 & multi-step forecasting & 27 & state & 40 \\
13 & long short-term memory & 26 & benchmark & 36 \\
14 & mackey-glass time series & 26 & machine learning & 29 \\
15 & chaotic time series & 25 & dynamical systems theory & 23 \\
\bottomrule
\end{tabularx}
\caption[Keyword and concept frequencies]{\textbf{Keyword and concept frequencies.} The two
lists rank the 15 most frequent keywords (DE) and OpenAlex concepts
(ID) separately. Each row pairs terms of the same rank. For example,
\textit{reservoir computing} ranks first among keywords (376 occurrences)
and second among concepts (239 occurrences). A record can contribute
the same term to both lists.}
\label{tab:keywords-concepts}
\end{table}

\begin{table}[t]
\centering
\begin{tabularx}{\linewidth}{@{}X r @{\hspace{3em}} r@{}}
\toprule
{\bfseries Forecast Domain} & {\bfseries n} & {\bfseries \%} \\
\midrule\addlinespace[2.5pt]
Synthetic and Benchmark Data & 258 & 35.5\% \\
Other Applications & 153 & 21.1\% \\
Environmental Applications & 92 & 12.7\% \\
Energy and Natural Resources & 66 & 9.1\% \\
Economics and Finance & 37 & 5.1\% \\
Health and Demography & 15 & 2.1\% \\
Retail and Commercial & 3 & 0.4\% \\
Operations and Supply Chain & 2 & 0.3\% \\
Not Identifiable & 100 & 13.8\% \\
\bottomrule
\end{tabularx}
\caption[Distribution of forecasting domains]{\textbf{Distribution of forecasting domains}
across the 726 included records. Each record contributes to one row.
The domains are ordered by frequency, with \textit{Not Identifiable}
listed last. The denominator includes the 100 records whose forecasting
target could not be determined. The percentages sum to 100.1\% because
of rounding.}
\label{tab:forecast-domains}
\end{table}

\clearpage
\begingroup
\small
\setlength{\tabcolsep}{4pt}
\setlength{\LTcapwidth}{\linewidth}
\begin{longtable}{@{}>{\raggedright\arraybackslash}p{110pt} C{24pt}
  >{\raggedright\arraybackslash}p{\dimexpr\linewidth-158pt-6\tabcolsep\relax}
  >{\raggedleft\arraybackslash}p{24pt}@{}}
\toprule
\textbf{First Author}
& \textbf{Year}
& \textbf{Paper}
& \textbf{n} \\
\midrule
\endfirsthead
\multicolumn{4}{l}{\tablename\ \thetable\ (continued)} \\
\toprule
\textbf{First Author}
& \textbf{Year}
& \textbf{Paper}
& \textbf{n} \\
\midrule
\endhead
\midrule
\multicolumn{4}{r}{Continued on next page} \\
\endfoot
\endlastfoot

Herbert Jaeger & \citeyear{JaegerHaas2004}
& Harnessing Nonlinearity: Predicting Chaotic Systems and Saving Energy in Wireless Communication
& 3,821 \\
\midrule

Jaideep Pathak & \citeyear{Pathak2018}
& Hybrid forecasting of chaotic processes: Using machine learning in conjunction with a knowledge-based model
& 307 \\
\midrule

Mushegh S. Rafayelyan & \citeyear{Rafayelyan2020}
& Large-Scale Optical Reservoir Computing for Spatiotemporal Chaotic Systems Prediction
& 188 \\
\midrule

Erik M. Bollt & \citeyear{Bollt2021}
& On explaining the surprising success of reservoir computing forecaster of chaos? The universal machine learning dynamical system with contrast to VAR and DMD
& 180 \\
\midrule

Huawei Fan & \citeyear{Fan2020}
& Long-term prediction of chaotic systems with machine learning
& 177 \\
\midrule

Ashesh Chattopadhyay & \citeyear{Chattopadhyay2020}
& Data-driven predictions of a multiscale Lorenz 96 chaotic system using machine-learning methods: reservoir computing, artificial neural network, and long short-term memory network
& 169 \\
\midrule

Filippo Maria Bianchi & \citeyear{Bianchi2015}
& Short-Term Electric Load Forecasting Using Echo State Networks and PCA Decomposition
& 167 \\
\midrule

Troy Arcomano & \citeyear{Arcomano2020}
& A Machine Learning-Based Global Atmospheric Forecast Model
& 158 \\
\midrule

Pei Chen & \citeyear{Chen2020}
& Autoreservoir computing for multistep ahead prediction based on the spatiotemporal information transformation
& 134 \\
\midrule

Meiling Xu & \citeyear{XuHan2016}
& Adaptive Elastic Echo State Network for Multivariate Time Series Prediction
& 127 \\
\midrule

Jonathan Dong & \hyperlink{cite.Dong2020}{2019}
& Optical Reservoir Computing Using Multiple Light Scattering for Chaotic Systems Prediction
& 127 \\
\midrule

Meng-Hua Yen & \citeyear{Yen2019}
& Application of the deep learning for the prediction of rainfall in Southern Taiwan
& 118 \\
\midrule

Erick López & \citeyear{Lopez2018}
& Wind Power Forecasting Based on Echo State Networks and Long Short-Term Memory
& 118 \\
\midrule

Ye Tian & \citeyear{Tian2018}
& Integration of a Parsimonious Hydrological Model with Recurrent Neural Networks for Improved Streamflow Forecasting
& 99 \\
\midrule

Kasidit Toprasertpong & \citeyear{Toprasertpong2022}
& Reservoir computing on a silicon platform with a ferroelectric field-effect transistor
& 94 \\*
\bottomrule
\caption[Most cited publications and global citation counts]{\textbf{Most cited publications and global citation counts.}
The 15 papers are listed by first author, year, and full title in
the order shown in Figure~\ref{fig:most-cited-papers}. For the paper by
\citeauthor{Dong2020}, OpenAlex records the online publication year
(2019), while the journal issue appeared in \citeyear{Dong2020}. The column
\textit{n} gives the number of citations recorded by OpenAlex at the
time of data collection, including citations from outside the review.}
\label{tab:most-cited-papers} \\
\end{longtable}
\endgroup

\begin{sidewaystable}[p]
\centering
\small
\setlength{\tabcolsep}{4pt}
\begin{tabular}{C{0.5cm} p{4.0cm} p{4.0cm} p{4.0cm} p{4.0cm} p{4.0cm}}
\toprule
\textbf{ID}
& \textbf{Reservoir computing}
& \textbf{Echo state networks}
& \textbf{Time series forecasting}
& \textbf{Stock price prediction}
& \textbf{Data-driven prediction} \\
\midrule\addlinespace[2.5pt]

1 & reservoir computing (376)
& echo state networks (346)
& time series forecasting (289)
& nonlinear dynamics (16)
& data-driven prediction (11) \\

2 & chaotic time series prediction (98)
& recurrent neural networks (127)
& quantum reservoir computing (44)
& stock price prediction (16)
& tipping points (9) \\

3 & chaotic systems (46)
& hyperparameter optimization (40)
& chaotic time series (25)
& noise robustness (13)
& turbulent flow (8) \\

4 & lorenz system (31)
& multi-step forecasting (27)
& quantum machine learning (20)
& reservoir parameter optimization (12)
& lyapunov time (7) \\

5 & nonlinear dynamical systems (30)
& long short-term memory (26)
& memory capacity (15)
& financial time series forecasting (11)
& singular value decomposition (6) \\

6 & nonlinear time series prediction (28)
& deep echo state network (22)
& mackey-glass system (12)
& multivariate time series forecasting (8)
& digital twin (5) \\

7 & mackey-glass time series (26)
& short-term forecasting (20)
& ridge regression (9)
& overfitting (6)
& empirical mode decomposition (5) \\

8 & computational efficiency (25)
& load forecasting (18)
& echo state property (8)
& chaos prediction (5)
& intrinsic mode functions (5) \\

9 & physical reservoir computing (23)
& gated recurrent unit (17)
& reservoir dynamics (8)
& s\&p 500 (5)
& missing data (4) \\

10 & long-term forecasting (21)
& spectral radius (16)
& deep reservoir computing (7)
& generalization (4)
& bifurcation (3) \\

11 & edge computing (14)
& extreme learning machine (14)
& logistic map (7)
& high-dimensional time series (4)
& crisis prediction (3) \\

12 & neuromorphic computing (14)
& artificial neural networks (13)
& short-term memory (7)
& sparse regression (4)
& early warning indicators (3) \\

13 & chaotic dynamics (13)
& feature selection (13)
& nisq devices (6)
& stock market prediction (4)
& fluid dynamics (3) \\

14 & lyapunov exponents (13)
& lstm (13)
& interpretability (5)
& technical indicators (4)
& laminar-turbulent transition (3) \\

15 & optical reservoir computing (13)
& particle swarm optimization (13)
& quantum chaos (5)
& lorenz 96 model (3)
& \\

\bottomrule
\end{tabular}
\caption[Leading keywords by thematic group]{\textbf{Leading keywords by thematic group.}
Each column corresponds to one circle in Figure~\ref{fig:thematic-map}
and lists up to 15 keywords in order of decreasing frequency. Numbers
in parentheses give occurrence counts across the included records.
Ties are ordered alphabetically. The final column lists all 14
keywords in the \textit{data-driven prediction} group.}
\label{tab:thematic-keywords}
\end{sidewaystable}

\newpage
\singlespacing 
\bibliography{references}
\end{document}